\documentclass[10pt,twocolumn,letterpaper]{article}
\usepackage[pagenumbers]{cvpr} 
\usepackage{booktabs}
\usepackage{multirow}
\usepackage{graphicx}
\usepackage{pifont}
\usepackage{algorithm}
\usepackage{algpseudocode}
\usepackage{placeins}
\usepackage{colortbl}
\usepackage[most]{tcolorbox}
\usepackage{enumitem}
\usepackage{listings}

\newcommand{\xmark}{\ding{55}}

\usepackage{microtype}

\renewcommand{\paragraph}[1]{\vspace{.5em}\noindent\textbf{#1}}

\definecolor{cvprblue}{rgb}{0.21,0.49,0.74}
\usepackage[pagebackref,breaklinks,colorlinks,allcolors=cvprblue]{hyperref}

\def\confName{CVPR}
\def\confYear{2027}

\title{ShotFix: Agentic Tree Search for Multi-Shot Video Generation}

\author{
Hyomin Kim$^{1}$ \quad Seohwan Yun$^{1}$ \quad Ye Rin Kim$^{1}$ \quad Donghwan Chi$^{1}$ \\
Yongjin Kim$^{1}$ \quad Doyup Lee$^{2\dagger}$ \quad Sungwoong Kim$^{1\dagger}$ \\[4pt]
$^{1}$Department of Artificial Intelligence, Korea University \qquad $^{2}$Runway \\
{\tt\small \{khmiee, jitoo6342, yerin-kim, zheedong, rla020, swkim01\}@korea.ac.kr} \\
{\tt\small doyup@runwayml.com}
}

\begin{document}
\maketitle

{\let\thefootnote\relax\footnotetext{$^{\dagger}$Corresponding authors.}}

\begin{abstract}
Video generation agents decompose a script into shots and generate each shot with off-the-shelf image and video models, yet a single pass often fails to follow the script: requested objects are omitted, actions are left incomplete, and characters drift from their reference images.
The same failure in the clip generated for a shot may stem from different inputs, such as the prompt, the reference images, or the keyframe, and the clip alone does not reveal which input is responsible.
Existing approaches to correcting these failures either resample without revising the inputs, or revise the inputs but carry a single candidate from one round to the next.
Since it is unknown in advance which correction will resolve a failure, several corrections have to be tried and their results kept.
We present ShotFix, a training-free multi-agent framework that corrects each shot by a \emph{tree search over corrections}.
The search is carried out by four VLM-based agents, which evaluate clips, propose corrections, select which corrections to run, and connect the finalized shots.
In specific, an \emph{Evaluator} reports the failures of each clip.
A \emph{Proposer} expands a failed clip into several corrections, each revising a different input that may be at fault.
Instead of running every correction, a \emph{Selector} reasons over the global record of the tree to decide which ones to run.
Finally, a \emph{Connector} carries newly introduced objects, places, and lasting state changes to the following shots.
Experiments on 30 multi-shot scripts show that ShotFix outperforms existing video generation agents in script following, cross-shot consistency, and motion quality.
\end{abstract}
\section{Introduction}
\label{sec:intro}
Recent video generation models have advanced rapidly in visual quality and temporal coherence, and can now render realistic scenes and complex motion from natural language instructions~\cite{yang2025cogvideox,wan2025wan,wu2025hunyuanvideo,seedance2026seedance,team2025kling,google2026omni12flash}.
This progress extends the scope of video generation from single clips to multi-shot videos that tell a story written as a script~\cite{lin2023videodirectorgpt,zhou2024storydiffusion,meng2026holocine,an2026onestory,zhao2025moviedreamer}.
Each shot must faithfully depict what the script specifies for it, while recurring characters, objects, and places, along with their states, must remain consistent across shots.

Video generation agents approach this task by using a large language model~(LLM) to plan the generation process and orchestrate off-the-shelf generation tools~\cite{wu2025automated,shi2025animaker,liang2025univa,song2026co,wang2026mavis,huang2026vimax,zeng2025coagent}.
A common pipeline divides the script into shot descriptions, generates a keyframe for each shot from reference images of its characters, and then generates a clip from the keyframe with an image-to-video model~\cite{hu2024storyagent,li2024anim,zheng2024videogen,huang2026vimax}.
However, the clip produced by a single pass often departs from the script or the reference images: requested objects are omitted, actions are left incomplete, and characters drift from their references.

These failures are hard to fix because the same failure can have different causes.
For example, a missing action may come from a video prompt that describes it vaguely or from a keyframe.
Fixing such a failure therefore requires exploring several possible causes, each with a correction that revises a different input, rather than committing to one.
Most existing methods fall short of this.
Single-path refinement methods~\cite{long2026vista,lai2026groundshot} revise the inputs from a critic's feedback, but carry a single candidate from one round to the next, typically the one judged best. 
Resampling methods~\cite{liu2025video,shi2025animaker} generate several candidates and select one by score, but may not revise the inputs in response to a failure, so a failure caused by the inputs then recurs in every candidate.

Exploring several corrections calls for branching, in which a failed clip is corrected in several ways and each result is kept as a starting point for further corrections.
Recent work increasingly realizes branching with tree search, both for LLM agents~\cite{yao2023tree,hao2023reasoning,zhou2023language} and for visual generation~\cite{shi2025animaker,subramaniam2026previewdiff}.
In visual generation, however, their branches differ only in the noise, the latent, or the prompt, and can not revise other inputs such as the keyframe~\cite{subramaniam2026previewdiff}.
We instead build the tree over corrections, in which each branch revises a different input of a failed clip.

Running every branch multiplies cost, since each correction requires another generation or editing call to an image or video model.
The search therefore has to choose which of the proposed corrections to run, and existing tree search methods make this choice by score.
However, a correction has no score until it is run, and a score-based search must therefore run the proposed corrections before it can compare them.
Moreover, a score does not tell which failure a result still has or what has already been tried for it.
The tree, in contrast, keeps a global record of every executed correction, noting which change was made for which failure and whether a vision-language model~(VLM) evaluator judged the failure to be resolved.
By reasoning over this record, an agent can rank the corrections that are proposed but not yet run before any of them is run.
A change that already failed to resolve the same failure is ranked last, whereas one that has resolved the failure in another branch or has not yet been tested is ranked first.
This ranking reads the failure descriptions and recognizes the same failure even when the evaluator words it differently per result.

We propose ShotFix, a training-free framework of four VLM-based agents that corrects each shot by a \emph{tree search over corrections}, in which the pending corrections are ranked by reasoning over the global record of the tree before they are run.
The search starts from several clips generated from the specification that a \emph{Planner} writes for the shot. 
The four agents then carry out the search and connect the shots.
An \emph{Evaluator} reports the failures of each new clip as text.
For each clip, a \emph{Proposer} reads its failures and proposes several corrections for the most important failure with multiple plausible causes.
A \emph{Selector} then reads the whole tree and ranks all corrections that have been proposed but not yet run.
Only the top-ranked ones are run, and each resulting clip is added to the tree with the outcome of its correction, until a clip has no failure or the budget is spent.
Since each shot is searched on its own, a \emph{Connector} finally carries the objects, places, and lasting state changes of a finalized shot over to the following shots to keep them consistent.

Our contributions are summarized below.
\begin{itemize}
    \item We cast the multi-shot video generation in an agent pipeline with external tools as a tree search over corrections.
    This allows several correction paths to be explored at once, each informed by the global history of the search.
    \item We design four VLM-based agents, an \emph{Evaluator}, a \emph{Proposer}, a \emph{Selector}, and a \emph{Connector}, that search the tree and connect the finalized shots.
    By reasoning over the global record of the tree, they find effective corrections at a lower cost than executing every proposed correction.
    \item Experiments on multi-shot scripts show that ShotFix follows the script more closely than existing video generation agents and than Best-of-$N$ sampling with the same number of clips, while also improving cross-shot consistency and motion quality.
\end{itemize}
\begin{figure*}[t]
\centering
\includegraphics[width=\textwidth]{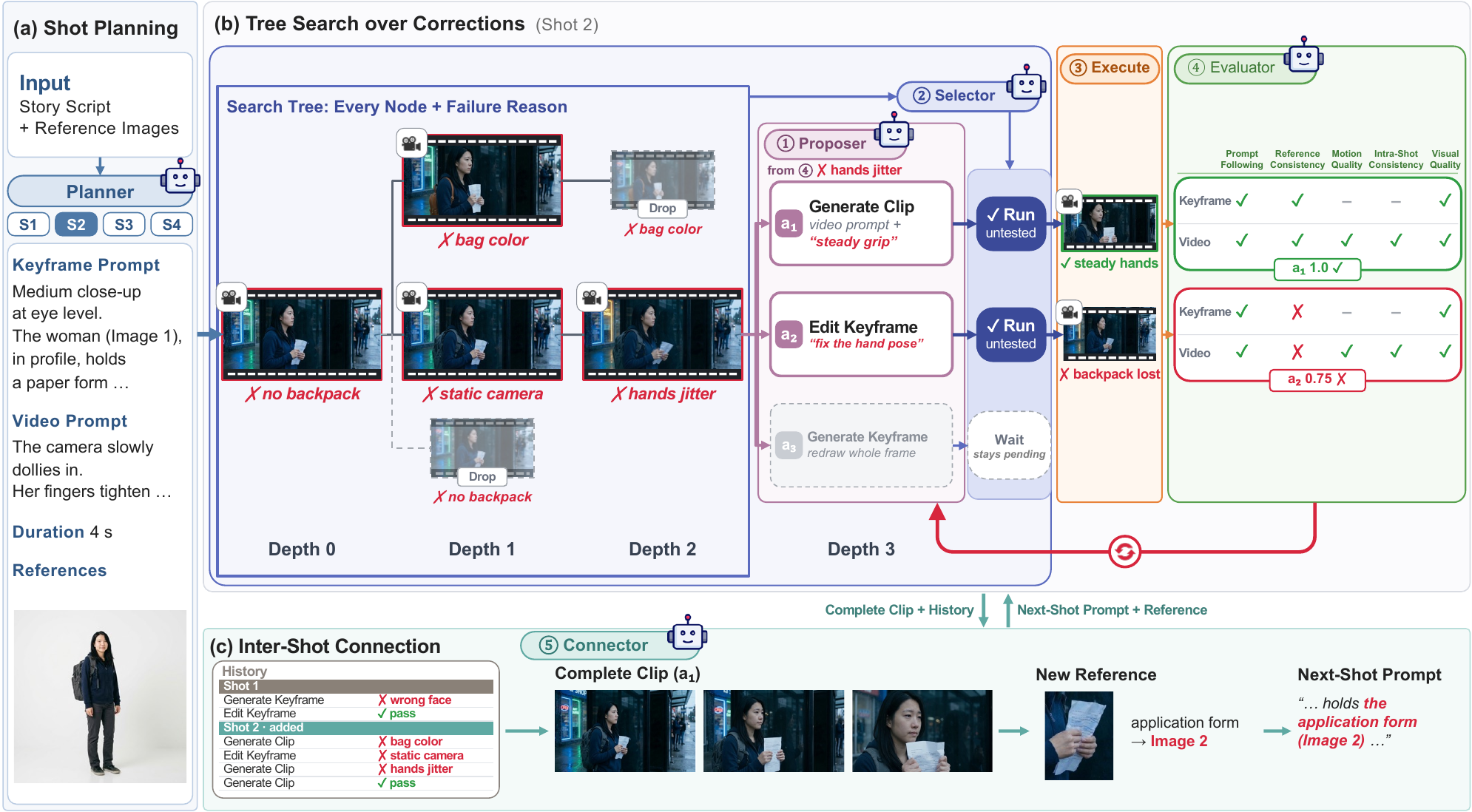}
\caption{Overview of ShotFix.
(a) The \emph{Planner} writes a specification for each shot of the script.
(b) For each shot, the \emph{Proposer} (1) proposes actions for the failures of a clip, the \emph{Selector} (2) ranks the pending actions of the whole tree, and the top-ranked ones are executed (3) and then evaluated by the \emph{Evaluator} (4).
(c) The \emph{Connector} (5) carries the objects, places, and lasting changes of the complete clip over to the following shots.}
\label{fig:main}
\end{figure*}

\section{Related Work}
\label{sec:related}

\subsection{Multi-Shot Video Generation Agents}

One line of work builds cross-shot consistency into the generator itself~\cite{meng2026holocine,an2026onestory,zhou2024storydiffusion,zhao2025moviedreamer}.
Video generation agents instead leave the generators unchanged and use an LLM to plan a multi-shot video and orchestrate the generators as off-the-shelf tools.
Agents without correction generate each shot from a fixed plan, either once~\cite{wu2025automated,hu2024storyagent,zheng2024videogen,liang2025univa} or by sampling several candidates and selecting the best~\cite{shi2025animaker,huang2026vimax}.
Since no candidate is generated in response to a failure, a failure caused by the inputs recurs in all of them.
Agents with correction add a VLM critic that inspects each keyframe or clip, and correct a failed shot by rewriting its prompt, regenerating its keyframe, or editing its plan~\cite{long2026vista,song2026vqqa,wang2026mavis,yin2026closed,song2026co,sun2026muse,chen2026better,lai2026groundshot}.
However, they refine each shot along a single path, carrying only one candidate from one round to the next, either the latest one or the one judged best.
Some of these agents record past failures and corrections~\cite{lai2026groundshot,chen2026better}, but use the record to constrain later generation or to order the next correction on that path.
In contrast, ShotFix keeps several corrected clips as branches, and uses the recorded outcomes to rank, before generation, the pending corrections of all branches.

\subsection{LLM-Guided Tree Search}
Iterative refinement methods such as Self-Refine~\cite{madaan2023self} and CRITIC~\cite{gou2024critic} improve outputs through feedback but follow a single trajectory, in which an early mistake constrains all later steps.
Tree search methods instead expand several alternatives from a shared intermediate state, which allows an alternative to be explored without restarting the whole process.
ToT~\cite{yao2023tree}, RAP~\cite{hao2023reasoning}, LATS~\cite{zhou2023language}, and ToolTree~\cite{yang2026tooltree} use an LLM to evaluate states, and then rank promising states and prune unproductive branches.
The ranking and pruning, however, follow a fixed rule over the LLM's scores, such as top-$k$ or Upper Confidence bounds applied to Trees~(UCT), even when the score is predicted before execution as in ToolTree.
A score does not tell which failure a state has or what has already been tried for it.
In ToT and LATS, it also becomes available only after a state is generated, which is costly when every expansion is a call to an image or video model.
ShotFix instead ranks the expansions that have not been executed from the recorded outcomes of those that have.

\subsection{Test-Time Search for Visual Generation}


Recent studies have extended test-time search to visual generation, exploring several candidates to improve the generated content.
Some methods search over the initial noise, intermediate latents, or partially generated frames of a single generator~\cite{liu2025video,he2025scaling,jun2026temporal}.
Others let a multimodal critic revise the prompt from an intermediate output~\cite{he2026test,subramaniam2026previewdiff}, and AniMaker~\cite{shi2025animaker} selects among candidate clips of each shot by Monte Carlo tree search.
All of these methods evaluate a candidate only after generating it, and select among the generated candidates by a score or a verifier.
Their candidates also differ only in the noise, the latent state, or the prompt, and a failure caused by another input, such as the keyframe, therefore remains in every candidate.
ShotFix instead branches over corrections of different inputs, and ranks them before generation from the failures and outcomes recorded in the tree.
\section{Method}

ShotFix generates a multi-shot video from a script in three stages, each carried out by agents built on a VLM, as illustrated in \Cref{fig:main}.
In shot planning (\Cref{fig:main}a), a \emph{Planner} divides the script into shots and writes a specification for each shot.
The tree search over corrections (\Cref{fig:main}b) corrects the failures of a shot's clips step by step.
In each step, an \emph{Evaluator} reports the failures of every new clip, and a \emph{Proposer} proposes actions that correct them.
A \emph{Selector} then ranks all actions that have been proposed but not yet executed, and selects the top-ranked ones for execution.
In inter-shot connection (\Cref{fig:main}c), a \emph{Connector} carries the objects, places, and lasting changes of the finalized shot over to the following shots.
The search and the connection are repeated for every shot in script order.

\subsection{Problem Formulation}
\label{subsec:formulation}

Given a script $S$ and reference images $\mathcal{R}^{\mathrm{char}}$ of its characters, the task is to generate a multi-shot video.
Each shot must depict the content that the script specifies for it.
Every character, object, and place must also keep the same appearance across shots, even when it has no reference image, unless the script changes that appearance.
For each shot, ShotFix generates several candidate videos, which we call clips, and selects one of them as the final clip of the shot.

The \emph{Planner} divides the script into $M$ shots and writes a specification for each of them:

\begin{equation}
\begin{aligned}
(x_1, \dots, x_M) &= \textsc{Planner}(S, \mathcal{R}^{\mathrm{char}}), \\
x_i &= (p^{\mathrm{img}}_i,\, p^{\mathrm{vid}}_i,\, \mathcal{R}_i,\, \ell_i),
\end{aligned}
\end{equation}
where $p^{\mathrm{img}}_i$ and $p^{\mathrm{vid}}_i$ are the initial keyframe and video prompts, $\mathcal{R}_i$ contains the reference images of the characters in the shot, and $\ell_i$ is the duration.
Since the rest of this subsection and \Cref{subsec:search} describe a single shot, we omit the index $i$ hereafter and write $x = (p^{\mathrm{img}}, p^{\mathrm{vid}}, \mathcal{R}, \ell)$.

Keyframes and clips are generated and edited by off-the-shelf image and video models, which we refer to as tools.
ShotFix controls only the inputs of these tools.
We denote the current prompts by \(\tilde p^{\mathrm{img}}\) and \(\tilde p^{\mathrm{vid}}\), initialized to \(p^{\mathrm{img}}\) and \(p^{\mathrm{vid}}\), respectively.
An image tool $\tau^{\mathrm{img}}$ generates a keyframe $z$, and a video tool $\tau^{\mathrm{vid}}$ then generates a clip $y$ of duration $\ell$ with $z$ as its first frame:
\begin{equation}
  z = \tau^{\mathrm{img}}(\tilde{p}^{\mathrm{img}}, \mathcal{R}), \qquad
  y = \tau^{\mathrm{vid}}(\tilde{p}^{\mathrm{vid}}, z, \ell).
  \label{eq:gen}
\end{equation}
We define a state as $s = (\tilde{p}^{\mathrm{img}}, \tilde{p}^{\mathrm{vid}}, z, y)$, a clip together with its keyframe and the prompts of the two.
An action $a = (\tau, c, I)$ specifies a tool $\tau \in \{\tau^{\mathrm{img}}, \tau^{\mathrm{vid}}\}$ and its arguments $c$ and $I$.
Here, $c$ is a prompt for generation or an instruction for editing, and $I$ denotes the visual inputs, such as reference images, a keyframe, a frame of a clip, or a whole clip.
Executing $a$ on a state $s$ yields a new state $s' = \mathrm{Exec}(s, a)$.
The available actions, such as rewriting the video prompt or editing the keyframe, are listed in Section~A.
For a state, the \emph{Evaluator} reports the failures of its clip and of its keyframe:
\begin{equation}
\label{eq:evaluator}
  (\mathcal{F}^{\mathrm{vid}}, \mathcal{F}^{\mathrm{key}}) = \textsc{Evaluator}(s, x), \quad
  \mathcal{F} = \mathcal{F}^{\mathrm{vid}} \cup \mathcal{F}^{\mathrm{key}},
\end{equation}
where $\mathcal{F}^{\mathrm{vid}}$ and $\mathcal{F}^{\mathrm{key}}$ contain the failures of the clip $y$ and of the keyframe $z$, each assessed against its own prompt in $x$ and $\mathcal{R}$.
Each failure is a text description of one defect, reported under one criterion of a fixed list of evaluation criteria.
The \emph{Evaluator} score of a clip is the fraction of the criteria under which no failure is reported for it.
We call a clip complete when $\mathcal{F}^{\mathrm{vid}} = \emptyset$.

For each shot, the search aims to obtain a complete clip at the lowest cost in tool and agent calls.
Its budget $B$ is the maximum number of clips it may generate, which counts the initial clips and one clip for every executed action, whether or not the clip is complete.
If the search ends without a complete clip, it returns the clip with the highest \emph{Evaluator} score.

\begin{figure*}[t]
\centering
\includegraphics[width=\textwidth]{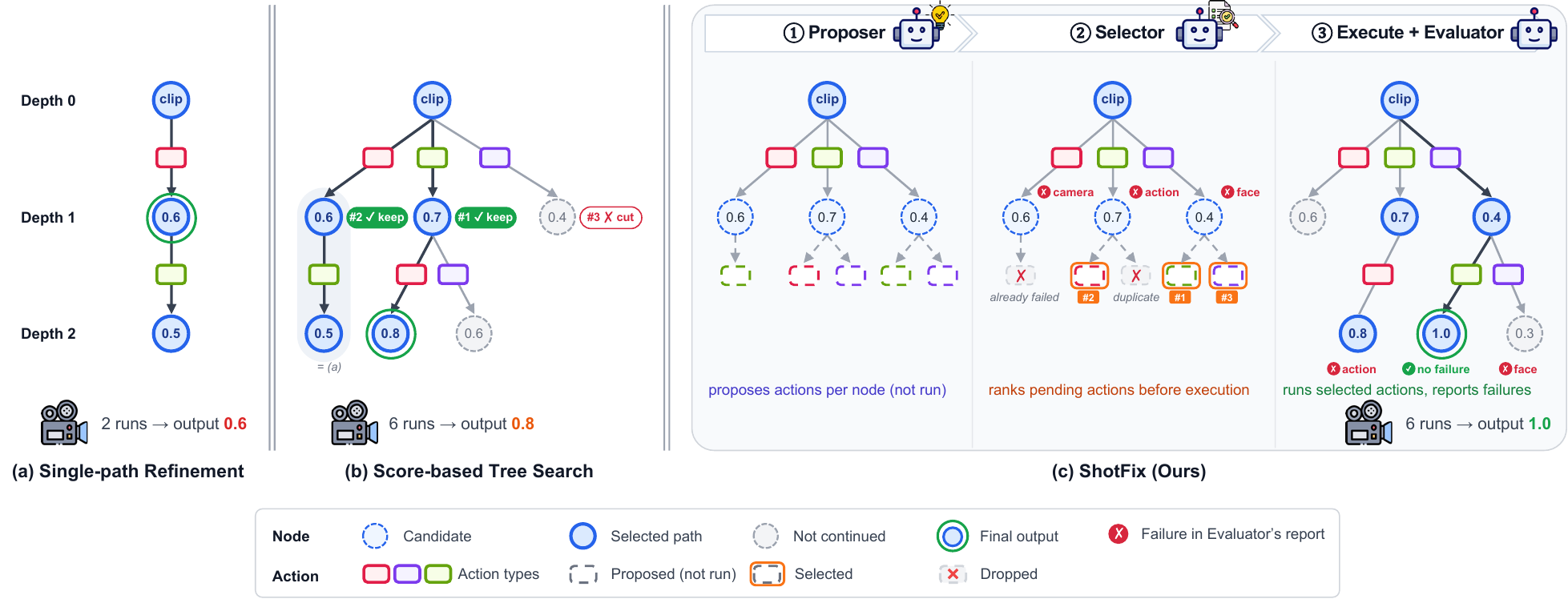}
\caption{
Comparison of refinement strategies.
(a) Single-path refinement applies one action to one clip per step, and continues from whichever of the clip and its result is judged better.
(b) Score-based tree search can compare only executed actions, so it executes every proposed action and then prunes the resulting clips by score.
(c) ShotFix ranks the pending actions before execution from the failures and the outcomes recorded in the tree, and executes only the top-ranked ones.
}
\label{fig:comparison}
\end{figure*}

\begin{algorithm}[t]
\caption{Tree search over corrections for one shot}
\label{alg:search}
\begin{algorithmic}[1]
\Require specification $x$, number of initial clips $n$, proposed actions per node $k$, executed actions per step $b$, clip budget $B$
\State $\mathcal{C}_0 \gets$ $n$ initial nodes generated from $x$ by \Cref{eq:gen}
\State $\mathcal{G}_0 \gets$ root with children $\mathcal{C}_0$, \ $\mathcal{Q}_0 \gets \emptyset$, \ $t \gets 0$
\Loop
    \For{each new node $v \in \mathcal{C}_t$}
        \State $(\mathcal{F}^{\mathrm{vid}}_v, \mathcal{F}^{\mathrm{key}}_v) \gets \textsc{Evaluator}(s_v, x)$
        \State $\mathcal{F}_v \gets \mathcal{F}^{\mathrm{vid}}_v \cup \mathcal{F}^{\mathrm{key}}_v$
        \State $\mathcal{A}_v \gets \textsc{Proposer}(x, v)$ \Comment{$|\mathcal{A}_v| \le k$}
        \State $\mathcal{Q}_t \gets \mathcal{Q}_t \cup \mathcal{A}_v$
    \EndFor
    \State \textbf{if} a clip is complete \textbf{or} $|\mathcal{V}_t| - 1 = B$ \textbf{then break}
    \State $\pi_t \gets \textsc{Selector}(x, \mathcal{G}_t, \mathcal{Q}_t)$ \Comment{$|\pi_t| \le b$}
    \State \textbf{if} $\pi_t = \emptyset$ \textbf{then break}
    \State $\mathcal{C}_{t+1} \gets$ a child of $u$ holding $\mathrm{Exec}(s_u, a)$ for each $a \in \pi_t$, where $a \in \mathcal{A}_u$
    \State $\mathcal{G}_{t+1} \gets \mathcal{G}_t$ with the nodes $\mathcal{C}_{t+1}$ and their edges added
    \State $\mathcal{Q}_{t+1} \gets \mathcal{Q}_t \setminus \pi_t$, \ $t \gets t + 1$
\EndLoop
\State \Return the clip with the highest Evaluator score in $\mathcal{G}_t$
\end{algorithmic}
\end{algorithm}

\subsection{Tree Search over Corrections}
\label{subsec:search}

\paragraph{Search tree.}
The search for a shot is recorded as a tree $\mathcal{G}_t = (\mathcal{V}_t, \mathcal{E}_t)$ with nodes $\mathcal{V}_t$ and edges $\mathcal{E}_t$, where $t$ counts the steps taken so far.
Each node $v \in \mathcal{V}_t$ holds a state $s_v$ and its failures $\mathcal{F}_v$.
Each edge $(u, a, v) \in \mathcal{E}_t$ connects a parent $u$ to a child $v$ through an executed action $a$, with $s_v = \mathrm{Exec}(s_u, a)$.
The search starts with $n$ initial clips generated from $x$ by \Cref{eq:gen}, each held by a child of the empty root.

\Cref{alg:search} summarizes the search.
We denote by $\mathcal{C}_t \subseteq \mathcal{V}_t$ the nodes most recently added to the tree and call them new nodes: $\mathcal{C}_0$ contains the $n$ initial nodes, and $\mathcal{C}_{t+1}$ the nodes produced at step $t$.
At step $t$, every new node $v \in \mathcal{C}_t$ is evaluated by \Cref{eq:evaluator}.
The \emph{Proposer} then proposes at most $k$ actions for $v$, given this node alone:
\begin{equation}
\mathcal{A}_v = \textsc{Proposer}(x, v), \qquad |\mathcal{A}_v| \le k,
\label{eq:proposer}
\end{equation}
where each action $a \in \mathcal{A}_v$ is proposed with its targets, the failures in $\mathcal{F}_v$ that $a$ aims to resolve.
An action that has been proposed but not executed is pending, and we denote the set of pending actions of the whole tree by $\mathcal{Q}_t$.
The \emph{Selector} then reads the whole tree and returns the top-ranked pending actions, limited by $b$ and by the remaining budget:
\begin{equation}
\begin{aligned}
\pi_t &= \textsc{Selector}(x, \mathcal{G}_t, \mathcal{Q}_t), \quad \pi_t \subseteq \mathcal{Q}_t, \\
|\pi_t| &\le \min(b,\ B - |\mathcal{V}_t| + 1).
\end{aligned}
\label{eq:selector}
\end{equation}
Each action in $\pi_t$ is executed on the node for which it was proposed, and the resulting nodes form $\mathcal{C}_{t+1}$.

When these nodes are evaluated at the next step, the incoming edge of each stores the outcome of its action: which of the targeted failures are gone in the child, which of them remain, and which failures are new.
The \emph{Selector} regards two failures as the same when they describe the same defect, even if the \emph{Evaluator} words it differently for the two clips.
Since $\mathcal{Q}_t$ contains the pending actions of every node and not only of the new ones, the search can return to an earlier node when the corrections of a later one fail.
The search ends when a clip is complete, when the tree holds $B$ clips and the budget is thus spent, or when $\pi_t$ is empty.


\paragraph{Evaluator.}
For every node, the \emph{Evaluator} assesses the clip and its keyframe separately, and reports a failure for every defect it finds under a criterion.
The keyframe is assessed on prompt following, reference consistency, and visual quality, and the clip additionally on intra-shot consistency and motion quality.
The keyframe is checked not only against the keyframe prompt but also as the starting point of the clip: it must show the state before the actions of the video prompt begin, and must not already show a result that the clip is supposed to produce.
Reporting the failures of the keyframe separately allows a failure of the clip to be traced to its keyframe.

\paragraph{Proposer.}
The \emph{Proposer} sees only $x$ and the node $v$ with the action that produced it, not the rest of the tree.
For each failure, it lists the plausible causes among the tool inputs, such as a prompt that omits a detail, too many events for the duration, or a keyframe that does not show the starting state.
Among the failures with several plausible causes, it selects the one most important for the shot as the focus and writes at least two corrections of it, each changing a different input and labeled with the cause it assumes.
Every other failure receives a single correction for its most likely cause, and without a focus these corrections form a single action.
Each action in $\mathcal{A}_v$ otherwise combines one correction of the focus with the corrections of the other failures that its tool can make, and the actions of a node thus differ only in how they correct the focus.
In \Cref{fig:main}b, for example, the \emph{Proposer} proposes three actions for a clip with jittering hands: rewriting the video prompt, editing the keyframe, and regenerating the keyframe.

\paragraph{Selector.}
The \emph{Selector} is called once per step, before any action is executed.
It reads a text record of the tree: the failures of each node and, for each action, the change it makes and the failures it targets.
An executed action also comes with its outcome.
Actions that make the same change are treated as equivalent, even when the \emph{Proposer} names different causes for them.
The \emph{Selector} forms $\pi_t$ in two stages, first excluding pending actions and then ranking the rest.

\textit{Stage 1: Exclusion.}
%
This stage excludes pending actions that are unlikely to help.
The failures of each new node are compared with those of its parent.
First, if the action that produced a node did not remove the focus failure it targeted, the correction has failed, and the pending actions of the node are excluded.
A node whose focus failure is gone is kept even if new failures appear, since they usually arise from regenerating the clip rather than from the change.
Second, if the record shows that a failure has persisted in every clip despite several kinds of change to the inputs, the actions that target only this failure are excluded.
Third, among pending actions that make the same change for the same failure, only one is considered at this step.


\textit{Stage 2: Ranking.}
%
This stage orders the remaining actions by the record of earlier corrections.
First, an action is ranked highest when its change has removed the same failure in another node or has not yet been tried for that failure, and $\pi_t$ takes actions of both kinds when both are available.
Second, an action whose change has already failed for the same failure is ranked last but not excluded, since the same change may succeed when the clip is generated again.
The top-ranked actions, up to the limit of \Cref{eq:selector}, form $\pi_t$.

\newcommand{\hmid}[1]{\raisebox{1.6ex}[0pt][0pt]{#1}}
\begin{table*}[t!]
\caption{
Comparison on 30 multi-shot scripts.
Cost is the average cost per script in dollars, given as tool cost + VLM cost.
All metrics are scaled to 0--100, and higher is better.
The best and second-best results are in \textbf{bold} and \underline{underlined}, respectively.
Detect., Char., Loc., Ref.\ Face, Plaus., Inter., and Avg.\ denote detection, character, location, face similarity to the reference image, physical plausibility, interaction, and average.
$^*$ The planner of the method is replaced by our Planner.
$^\dagger$ Evaluated on 29 scripts, as one script could not be completed.
$^\S$ Averaged over the scripts on which the metric is defined for every method reporting it.
A dash marks a value that does not apply.
}
\label{tab:main}
\centering
\resizebox{\textwidth}{!}{%
\begin{tabular}{@{}lc cccccc cccccccc ccc ccc@{}}
\toprule
 &  &
  \multicolumn{6}{c}{\textbf{Story-Video Alignment (SA)}} &
  \multicolumn{8}{c}{\textbf{Video Consistency (VC)}} &
  \multicolumn{3}{c}{\textbf{Motion Quality (MQ)}} &
  \multicolumn{3}{c}{\textbf{Visual Quality (VQ)}} \\
\cmidrule(lr){3-8} \cmidrule(lr){9-16} \cmidrule(lr){17-19} \cmidrule(l){20-22}
\textbf{Method} & \textbf{Cost (\$)} & & & & & & & &
  \multicolumn{3}{c}{\textbf{Within Shot}} & \multicolumn{4}{c}{\textbf{Across Shots}} & & & & & & \\
\cmidrule(lr){10-12} \cmidrule(lr){13-16}
 &  & \hmid{Detect.} & \hmid{Char.} & \hmid{Loc.} & \hmid{Action} & \hmid{Camera} & \hmid{\textbf{Avg.}} &
  \hmid{Ref.\ Face} & Subject & Flicker & \textbf{Avg.} & Face$^\S$ & Scene$^\S$ & State$^\S$ & \textbf{Avg.}$^\S$ &
  \hmid{Plaus.} & \hmid{Inter.} & \hmid{\textbf{Avg.}} &
  \hmid{DOVER} & \hmid{MUSIQ} & \hmid{\textbf{Avg.}} \\
\midrule
\multicolumn{22}{@{}l}{\textit{Standalone multi-shot generators}} \\
HoloCine~\cite{meng2026holocine} & -- & 71.5 & 89.9 & \textbf{87.5} & 50.8 & 56.5 & 71.2 & -- & 83.2 & 96.6 & 89.9 & -- & 69.2 & 70.4 & -- & 83.8 & 71.4 & 77.6 & 39.4 & 47.0 & 43.2 \\
\midrule
\multicolumn{22}{@{}l}{\textit{Agents without correction}} \\
Single-pass & 1.88 + 0.03 & \underline{95.1} & 95.1 & 82.5 & 81.3 & 78.2 & 86.4 & 35.7 & 91.8 & \underline{97.2} & 94.5 & 88.1 & 42.6 & \textbf{83.5} & 71.4 & \underline{92.9} & 77.3 & 85.1 & \underline{73.5} & 69.9 & \underline{71.7} \\
ViMax$^*$~\cite{huang2026vimax} & 4.70 + 0.17 & 94.1 & 93.3 & 81.7 & 81.2 & 77.9 & 85.6 & 33.0 & \textbf{92.5} & \textbf{97.7} & \textbf{95.1} & 86.6 & 67.1 & 80.0 & 77.9 & 91.4 & \underline{79.9} & \underline{85.7} & 70.5 & 69.1 & 69.8 \\
AniMaker$^{*\dagger}$~\cite{shi2025animaker} & 7.64 + 0.10 & 94.1 & 95.3 & \underline{85.3} & 79.9 & 75.8 & 86.1 & \underline{35.8} & \underline{92.3} & \underline{97.2} & \underline{94.8} & 82.2 & 39.8 & 77.6 & 66.5 & 91.2 & 79.2 & 85.2 & \textbf{74.3} & \textbf{70.2} & \textbf{72.2} \\
\midrule
\multicolumn{22}{@{}l}{\textit{Agents with correction}} \\
VQQA$^*$~\cite{song2026vqqa} & 7.47 + 0.87 & \underline{95.1} & \underline{95.4} & 82.5 & \underline{82.6} & \underline{78.3} & \underline{86.8} & \textbf{36.0} & 91.6 & 97.1 & 94.3 & \textbf{90.1} & 36.1 & 82.0 & 69.4 & 91.0 & 77.0 & 84.0 & 73.3 & \underline{70.0} & \underline{71.7} \\
EvoState$^{*\dagger}$~\cite{yin2026closed} & 2.07 + 0.13 & 94.1 & 92.4 & 84.5 & 80.5 & 71.0 & 84.5 & 32.3 & 92.2 & 97.0 & 94.6 & \underline{89.6} & \underline{70.1} & 79.4 & \underline{79.7} & 89.7 & 76.3 & 83.0 & 71.7 & \textbf{70.2} & 71.0 \\
\midrule
\textbf{ShotFix (ours)} & 11.66 + 1.45 & \textbf{95.5} & \textbf{95.9} & \textbf{87.5} & \textbf{86.0} & \textbf{82.6} & \textbf{89.5} & 35.3 & 92.1 & \underline{97.2} & 94.6 & 85.0 & \textbf{74.6} & \underline{82.2} & \textbf{80.6} & \textbf{95.1} & \textbf{80.2} & \textbf{87.7} & 72.5 & 69.9 & 71.2 \\
\bottomrule
\end{tabular}%
}
\end{table*}

\subsection{Inter-Shot Connection}
The search for a shot uses only the specification of that shot, and an object or a place without a reference image is therefore generated anew in every shot.
After each shot is finalized, the \emph{Connector} updates the specifications of the following shots from the final clip and the script.
For example, it adds a reference image for an object that is named in a later shot, cropped from a frame of the clip, and for a place that a later shot shares, taken from a frame with the people removed.
When a character or an object changes its appearance in a lasting way, the \emph{Connector} edits the corresponding reference image to show the new state.
Anything that the script does not specify and no later shot requires, such as an unrequested change of clothing, is regarded as an artifact of the generator and is not carried over.
In \Cref{fig:main}c, the application form is cropped from the final clip and added as a reference image, and the next shot’s prompt is revised to refer to it.

\subsection{Comparison with Other Refinement Strategies}
\Cref{fig:comparison} contrasts ShotFix with two alternatives.
Single-path refinement (a) carries a single candidate from one round to the next, typically the one judged best~\cite{long2026vista,lai2026groundshot}.
A correction may remove the targeted failure while a new one arises.
The resulting clip is then judged worse and discarded, and the next round starts again from a clip that still has the targeted failure.
Score-based tree search (b) keeps several branches but can compare only generated clips: it either generates every candidate and then prunes by score~\cite{yao2023tree}, or chooses the node to expand from the ranks of the clips already generated~\cite{shi2025animaker}.
The cost of an action is therefore paid before the action can be judged.
ShotFix (c) instead ranks the pending actions before execution and spends the tool calls of a step only on the top-ranked ones.

Running single-path refinement several times in parallel also explores several corrections, but the paths do not see each other's history, like the reasoning chains of self-consistency~\cite{wang2022self}.
As Tree of Thoughts~\cite{yao2023tree} notes for such chains, alternatives are not explored at intermediate steps, and there is no lookahead or backtracking.
In ShotFix, alternatives branch from any intermediate clip, and each correction's outcome informs the ranking in every branch.


\section{Experiments}

\subsection{Experimental Setup}

\paragraph{Dataset and metrics.}
We evaluate on 30 scripts selected from MSAVBench~\cite{wei2026msavbench}, each with four shots that show human characters in realistic settings.
Since none of our metrics evaluates audio, we remove the descriptions of audio from the prompts.
One reference image per character is generated with Gemini 3.1 Flash Image (Nano Banana 2)~\cite{google2026nanobanana2} and provided to every method that accepts image references.
We report four groups of metrics adopted from MSVBench~\cite{shi2026msvbench} and EntityBench~\cite{he2026entitybench}.
Story-Video Alignment (SA) checks whether the scripted characters, places, objects, actions, and camera settings appear in each shot.
Video Consistency (VC) is reported at three levels: the similarity of each character's face to its reference image, the stability of the subject and of brightness within a shot, and the agreement of faces, scenes, and persistent states across shots.
Motion Quality (MQ) rates physical plausibility and the interaction between entities.
Visual Quality (VQ) measures the perceptual quality of each clip.
The metrics that require judging content are graded by a VLM, and we revise their graders for reliability while keeping the definitions of the metrics.
The same graders are applied to all methods, and every video is scored three times and the mean reported to reduce variance.
We also report the cost per script in dollars, split into generation tools and VLM calls.

\paragraph{Baselines.}
We compare ShotFix against three types of baselines: (i) a standalone multi-shot generator, HoloCine~\cite{meng2026holocine}, a text-to-video model that produces all shots of a script in a single call and takes no reference images; (ii) agents without correction, namely Single-pass, which generates one keyframe and one clip per shot, ViMax~\cite{huang2026vimax}, and AniMaker~\cite{shi2025animaker}; and (iii) agents with correction, namely VQQA~\cite{song2026vqqa} and EvoState~\cite{yin2026closed}.
All agents receive the same shot specifications from our \emph{Planner}, including the shot durations, and each baseline keeps its own evaluator and correction procedure.
Methods without released code are implemented from their papers.

\paragraph{Implementation details.}
All agents of ShotFix are built on Gemini 3.8 Flash~\cite{google2026gemini38flash}, with Gemini 3.1 Flash Image as the image tool and Gemini Omni 1.2 Flash~\cite{google2026omni12flash} as the video tool.
The agent baselines use the same VLM and the same tools.
We set $n = 3$ initial clips, $k = 3$ proposed actions per node, $b = 3$ executed actions per step, and a budget of $B = 12$ clips per shot, which allows at most nine corrections.
Further implementation details, including the prompts, are given in Section~A, the dataset and metrics in Section~B, the baselines in Section~C, and results with other values of $n$, $k$, $b$, and $B$ and with open-source models in Section~D.

\begin{figure}[t]
\centering
\includegraphics[width=\linewidth]{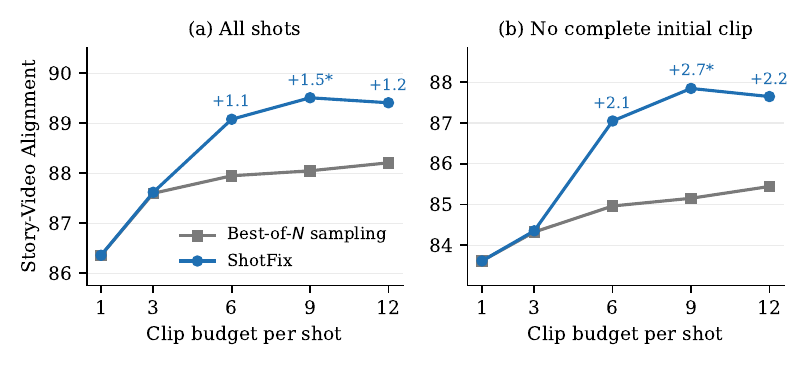}
\caption{
Story-Video Alignment against the clip budget per shot.
At each budget, a method returns the clip that its final rule selects among the clips generated so far.
The numbers above ShotFix give its difference from Best-of-$N$ sampling, and $^*$ marks a difference whose 95\% bootstrap interval over scripts excludes zero.
ShotFix is run without the \emph{Connector}.
}
\label{fig:budget}
\end{figure}

\begin{figure*}[t]
\centering
\includegraphics[width=\textwidth]{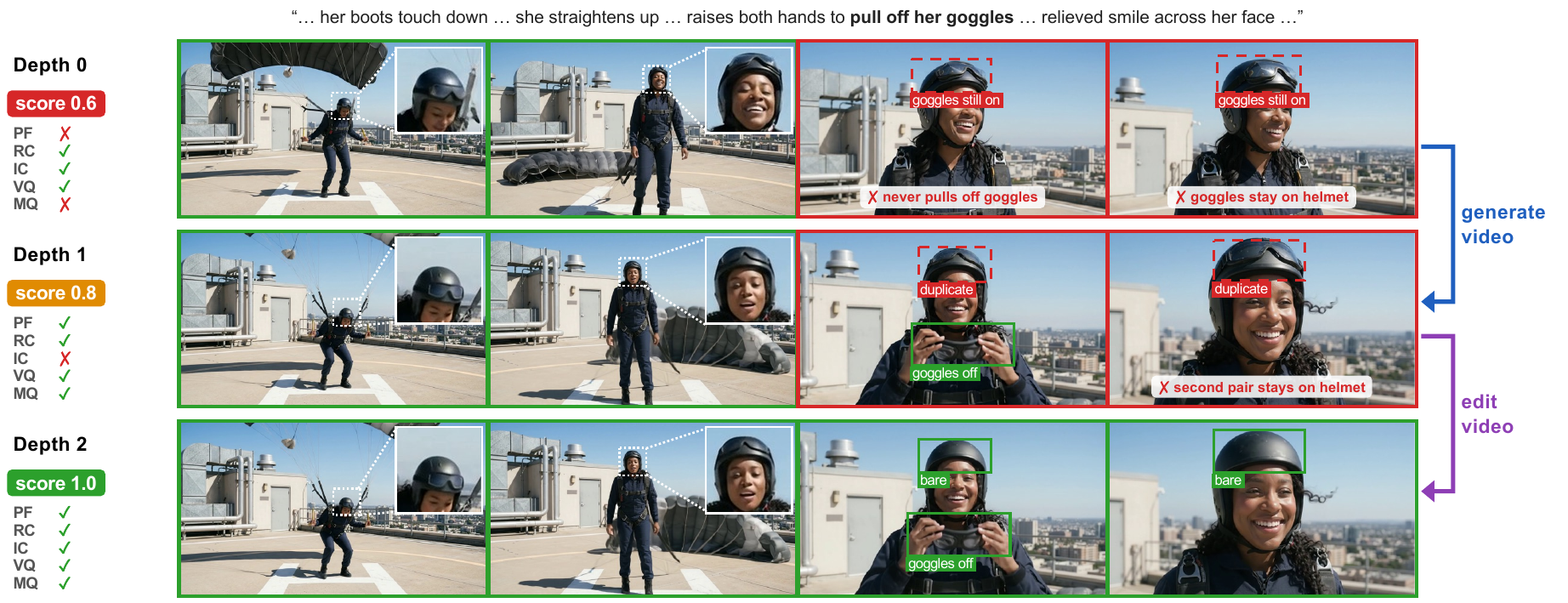}
\caption{Qualitative example of ShotFix on one shot, where the script requires the character to pull off her goggles.
At depth~0, the goggles stay on, failing prompt following (PF) and motion quality (MQ).
Regenerating the clip with a rewritten prompt fixes this at depth~1 but leaves a second pair on the helmet, an intra-shot consistency (IC) failure.
Editing the clip removes the duplicate, and the clip at depth~2 passes all criteria.
Scores are \emph{Evaluator} scores; RC and VQ denote reference consistency and visual quality.
}
\label{fig:qualitative}
\end{figure*}

\subsection{Results}
\Cref{tab:main} compares ShotFix with the baselines.
ShotFix obtains the highest Story-Video Alignment, 89.5, against 86.8 for VQQA, the best baseline on this metric, and 86.4 for Single-pass.
The gain lies in Location, Action, and Camera, which rise over VQQA from 82.5 to 87.5, from 82.6 to 86.0, and from 78.3 to 82.6, whereas Detection and Character stay between 92.4 and 95.9 for all agents.
Failures of action and camera appear only in the generated clip, and their cause may lie in the keyframe as well as in the video prompt.
ViMax checks only keyframes and VQQA rewrites only the video prompt, and both remain within one point of Single-pass, at 85.6 and 86.8.
ShotFix instead evaluates every clip and tries corrections that change different inputs, and thus addresses both causes.

The gain in SA is not explained by the larger budget.
Best-of-12 sampling spends \$15.37 per script, more than the \$13.11 of ShotFix, and reaches an SA of 88.2 in \Cref{tab:abl-structure}.
\Cref{fig:budget} compares the two at the same number of clips, where both share the first three clips.
From 3 to 9 clips, ShotFix gains 1.9 points of SA whereas Best-of-$N$ gains 0.5, and on the 65 shots without a complete initial clip the gains are 3.5 and 0.8.
An additional clip spent on a correction thus raises SA about four times as much as an additional sample.
With only 6 clips, ShotFix already reaches 89.1, above the 88.2 of Best-of-12.
At 9 clips, ShotFix exceeds Best-of-$N$ at the same budget by 1.5 points, and on the shots without a complete initial clip it exceeds even Best-of-12 by 2.4 points.
Of these 65 shots, ShotFix completes 31, whereas nine more samples complete only 21.
In 11 of the 31, a correction on the path to the returned clip changes the keyframe, and in 16 the completing correction is not the first one that the \emph{Proposer} lists.

Across shots, ShotFix obtains the highest average, 80.6, against 79.7 for EvoState and 71.4 for Single-pass.
Most of the difference lies in Scene, which is computed on the 14 scripts on which every method reports it.
Single-pass and VQQA generate each shot independently and score 42.6 and 36.1.
The \emph{Connector} raises ShotFix to 74.6 by passing a reference image of the place from the final clip to the following shots, a gain of 32.0 and 38.5 points.
ViMax and EvoState also carry information from earlier shots, the former through a frame used as a reference for the keyframe and the latter through references updated from the observed states, and reach 67.1 and 70.1.
HoloCine, which generates all shots in a single call, reaches 69.2 on Scene but obtains the lowest SA, 71.2.
ShotFix also obtains the highest Motion Quality, 87.7 against 85.7 for ViMax, while Visual Quality and within-shot consistency stay close to the best agent, at 71.2 against 72.2 and 94.6 against 95.1.

\Cref{fig:qualitative} shows a search on one shot.
The first clip never shows the goggles being pulled off, a failure visible only in the generated clip.
A rewritten video prompt resolves it but leaves a duplicate pair of goggles, which editing the clip then removes.
The two failures are thus resolved by changing different inputs.
Moreover, we conduct a human evaluation that compares ShotFix with the baselines, and refer in the Section~E.
Further qualitative examples are given in the Section~F.

\subsection{Ablation Study}
\label{subsec:ablation}
The ablations use the same 30 scripts, with the same specifications from our \emph{Planner} and shared initial clips for all variants.
All variants search each shot independently without the \emph{Connector}.

\begin{table}[t]
\centering
\small
\caption{
Ablation on the search structure, with the same initial clips and without the \emph{Connector} except in the last row.
Rounds is the average number of generation rounds per shot, where the clips of a round are generated in parallel.
Metrics and cost follow \cref{tab:main}, with VC given as within-shot / across-shot.
}
\label{tab:abl-structure}
\resizebox{\linewidth}{!}{
\begin{tabular}{@{}lcc cccc cc@{}}
\toprule
\textbf{Method} & \textbf{\#Initial} & \textbf{Correction} & \textbf{SA} & \textbf{VC} & \textbf{MQ} & \textbf{VQ} & \textbf{Rounds} & \textbf{Cost (\$)} \\
\midrule
Single-pass           & 1  & \xmark            & 86.4 & 94.5 / 71.4 & 85.1 & \textbf{71.7} & 1.0 & 1.88 + 0.03 \\
Best-of-3 sampling    & 3  & \xmark            & 87.5 & \underline{94.6} / \underline{71.7} & 87.2 & \textbf{71.7} & 1.0 & 5.60 + 0.33 \\
Best-of-12 sampling   & 12 & \xmark            & 88.2 & \textbf{94.8} / \textbf{73.3} & 86.2 & \textbf{71.7} & 1.0 & 14.55 + 0.82 \\
Sequential refinement & 1  & single path       & 88.7 & 94.5 / 69.0 & 87.5 & 71.4 & 5.2 & 9.03 + 1.11 \\
Parallel refinement   & 3  & independent paths & \underline{89.0} & \underline{94.6} / 69.7 & \underline{87.9} & 71.5 & 2.2 & 11.62 + 1.11 \\
\midrule
\rowcolor{blue!15}
ShotFix w/o Connector & 3  & tree              & \textbf{89.4} & \underline{94.6} / 70.2 & \textbf{88.1} & \underline{71.6} & 2.3 & 11.93 + 1.43 \\
ShotFix               & 3  & tree              & 89.5 & 94.6 / 80.6 & 87.7 & 71.2 & 2.2 & 11.66 + 1.45 \\
\bottomrule
\end{tabular}
}
\end{table}

\paragraph{Search structure.}
\Cref{tab:abl-structure} compares search structures under a budget of at most 12 clips per shot.
Best-of-$N$ sampling generates up to $N$ clips, each from its own keyframe, and applies no correction.
Sequential refinement corrects a single clip repeatedly and keeps a corrected clip only when its \emph{Evaluator} score is not lower, and parallel refinement runs it independently from three initial clips.
ShotFix applies up to the same number of corrections as parallel refinement within a single tree.
All correction variants use the same \emph{Evaluator} and \emph{Proposer}, and in sequential and parallel refinement the \emph{Proposer} also reads the corrections already tried on its path.
Best-of-12 gains only 0.7 in SA over Best-of-3 at more than twice the cost, whereas all three correction structures exceed it at a lower cost.
Their SA is comparable, from 88.7 to 89.4, which indicates that the gain comes from correcting reported failures more than from a particular structure.
They also reach the highest MQ, between 87.5 and 88.1, as motion failures are the second most frequent failure that the \emph{Evaluator} reports, while VQ and within-shot consistency, which depend mainly on the shared tools, stay within 0.3 points.
The structures differ in the number of rounds: sequential refinement applies one correction at a time and needs 5.2 rounds per shot, whereas parallel refinement and the tree need 2.2 and 2.3.

\paragraph{Effect of the Connector.}
The structures above treat each shot independently, and none of them improves consistency across shots.
Adding the \emph{Connector} to ShotFix raises across-shot consistency from 70.2 to 80.6, as shown in \Cref{tab:abl-structure}.
Most of this gain comes from Scene, one of the three across-shot metrics of \Cref{tab:main}, which rises from 44.0 without the \emph{Connector} to 74.6 with it.
A place has no reference image in the specification and is rendered anew in every shot, whereas the \emph{Connector} takes it from the final clip and provides it to the later shots that share the place.
SA and cost remain nearly unchanged, which shows that the \emph{Connector} improves consistency without reducing alignment.


\begin{table}[t]
\centering
\small
\caption{
Ablation on selection of actions to execute, without the \emph{Connector}.
Input is what the selection reads.
Metrics and cost follow \cref{tab:main}, with VC as within-shot / across-shot.
}
\label{tab:abl-selection}
\resizebox{\linewidth}{!}{
\begin{tabular}{@{}llcccccc@{}}
\toprule
\textbf{Selection} & \textbf{Input} & \textbf{SA} & \textbf{VC} & \textbf{MQ} & \textbf{VQ} & \textbf{Clips} & \textbf{Cost (\$)} \\
\midrule
Score-based      & scores     & 89.2 & 94.6 / 72.9 & 88.2 & 71.6 & 7.2 & 14.20 + 1.16 \\
\rowcolor{blue!15}
ShotFix w/o Connector  & whole tree & 89.4 & 94.6 / 70.2 & 88.1 & 71.6 & 6.6 & 11.93 + 1.43 \\
\bottomrule
\end{tabular}
}
\end{table}

\paragraph{Selection of the actions to execute.}
\Cref{tab:abl-selection} compares how the actions to execute are selected.
Score-based selection executes all pending actions and then compares the resulting clips by their \emph{Evaluator} scores, whereas the \emph{Selector} chooses before execution.
The two variants reach a similar SA, 89.2 and 89.4.
Selecting before execution, however, generates 6.6 clips per shot instead of 7.2 and lowers the cost from \$15.36 to \$13.36 per script, which saves budget without executing the actions that are not selected.
\section{Conclusion}
\label{sec:conclusion}

We presented ShotFix, a training-free framework of VLM-based agents that corrects each shot of a multi-shot video by a tree search over corrections.
Each failed clip branches into corrections that revise different inputs, and the corrections to run are chosen by reasoning over the global record of the tree rather than by running them all.
On 30 multi-shot scripts, ShotFix follows the script more closely than existing video generation agents and than Best-of-$N$ sampling with the same number of clips, while improving cross-shot consistency and motion quality.
ShotFix remains bounded by its tools and its evaluator: a failure that the tools cannot avoid stays in every clip, and a failed correction can leave a shot worse than a new sample.
Extending the corrections to the choice of tools and strengthening the evaluator are natural directions for future work.
\section*{LLM Usage Statement}

In this work, we used generative AI tools, namely Anthropic's Claude and Google's Gemini models, for writing assistance, research ideation, code implementation, and data preparation.
For writing, we used them to refine phrasing, correct grammar, and improve the clarity of the manuscript.
For research ideation, we used them to discuss research directions and alternative designs of the proposed framework.
For implementation, we used them to generate code for the proposed framework, the baselines, and the evaluation pipeline.
For data, we used them to assist in selecting and editing the evaluation scripts and to generate the character reference images.
All AI-assisted text, code, and data were reviewed by the authors, who take full responsibility for the final content of this work.
\section*{Acknowledgment}
This work was supported by the National Research Foundation of Korea (NRF) grant funded by the Korea government (MSIT) (No. RS-2024-00353007, 50\%), and by the Institute of Information \& communications Technology Planning \& Evaluation (IITP) grant funded by the Korea government (MSIT) (No. RS-2019-II190079, Artificial Intelligence Graduate School Program (Korea University), 50\%).



\clearpage
\maketitlesupplementary
\appendix

\section{Implementation Details}
\label{sec:supp_impl}

\subsection{Models and Settings}
The agents of ShotFix are built on a VLM, Gemini 3.8 Flash~\cite{google2026gemini38flash}, and the tools are the image and video models that generate and edit keyframes and clips.
Every agent call uses seed 42, and the temperature of each agent is given in its subsection below.
An agent whose subsection states no thinking level runs with the default thinking level of the API.
Keyframes are generated and edited by Gemini 3.1 Flash Image~\cite{google2026nanobanana2} at an aspect ratio of 16:9.
Clips are generated and edited by Gemini Omni 1.2 Flash~\cite{google2026omni12flash} at 720p and 16:9.
The action that carries an edit of one frame through the whole clip uses Runway Aleph~2~\cite{runway2026aleph2}, and it is executed once in the main run.
A failed agent call is retried up to 3 more times with the next seed, and a failed tool call up to 2 more times.

\subsection{Search}
\label{sec:supp_search}
ShotFix searches each shot of a script in its own tree.
With the \emph{Connector}, the shots of a script are searched one after another in script order.
When the \emph{Connector} changes the specification of a shot, the search of that shot starts from 3 new initial clips made from the changed specification, and otherwise it reuses the search of the run without the \emph{Connector}.
Without the \emph{Connector}, the shots are searched independently and in parallel.
The tree of a shot starts from $n=3$ initial clips, which differ only in their seeds, 42, 43, and 44.
For each of them, a keyframe is generated from the keyframe prompt, and a clip is then generated from that keyframe and the video prompt.
At each step, the \emph{Evaluator} judges every new node, the \emph{Proposer} proposes at most $k=3$ actions for each new node, and the \emph{Selector} chooses at most $b=3$ of all pending actions in the tree, which are executed in parallel.
The budget is $B=12$ clips per shot, and a failed tool call produces no clip and does not count toward it.
A clip is complete when it passes every criterion on which the \emph{Evaluator} judges the clip.
The search of a shot ends when a clip is complete, when the tree holds 12 clips, or when no action is left to execute.
It returns the clip with the highest \emph{Evaluator} score, preferring among equal scores a clip whose keyframe has not been changed and then the one generated first.
In the main run, which uses the \emph{Connector}, the unchanged keyframe decides between clips of equal score in only 1 of the 120 shots. 
An initial clip is already complete in 57 of the 120 shots, and these shots receive no correction.
The other 63 shots use 9.5 clips on average, and their search ends with a complete clip in 33, with the budget used up in 28, and with no action left in 2.
In 35 of these 63 shots, the returned clip is a corrected clip, made from an initial clip by 1 correction in 27, by 2 corrections in a row in 7, and by 3 in 1.

\begin{table}[t]
\centering
\small
\caption{
Criteria and sub-criteria of the \emph{Evaluator}. 
Those marked $^\ast$ apply only to the clip, and the others apply to both the keyframe and the clip.
}
\label{tab:supp_criteria}
\begin{tabular}{@{}l>{\raggedright\arraybackslash}p{4.6cm}@{}}
\toprule
Criterion & Sub-criteria \\
\midrule
Prompt following & setting, subjects, composition, counts, placement, actions$^*$, camera motion$^*$, duration$^*$ \\
Reference consistency & face, hair, build, clothing, accessories, objects \\
Intra-shot consistency$^*$ & characters, objects, setting \\
Visual quality & clarity, coherence, stability$^*$, geometry, anatomy, objects \\
Motion quality$^*$ & completion, pace, physics \\
\bottomrule
\end{tabular}
\end{table}

\subsection{Evaluator}
The \emph{Evaluator} judges the clip of every node and, before the node is corrected, its keyframe, in separate calls on the criteria of \Cref{tab:supp_criteria}.
It runs at temperature 0 with a medium thinking level.
The clip is watched at 8 frames per second and judged against the original video prompt, the planned duration, and the reference images.
The keyframe is judged on the first frame of the clip against the keyframe prompt and the reference images, and must also show the moment before the action of the video prompt begins.
For each criterion, the \emph{Evaluator} first writes its reasoning for every sub-criterion, comparing what the prompt asks for with what the clip or keyframe actually shows.
It then gives a verdict of pass or fail, which is fail when any sub-criterion is clearly not met.
The \emph{Selector} reads the reasoning of each failed criterion as one failure, which can describe several defects, and the \emph{Proposer} reads the reasoning of every criterion, including the criteria that pass.
The \emph{Evaluator} score of a clip is the fraction of its criteria that pass.

\begin{table*}[t]
\centering
\small
\caption{Changes that an action of the \emph{Proposer} can make, with the tool that the action calls. Kept is what the new clip takes unchanged from its parent.}
\label{tab:supp_actions}
\begin{tabular}{@{}llll@{}}
\toprule
Tool & Change & Modified & Kept \\
\midrule
generate video & Rewrite the video prompt & video prompt & keyframe \\
 & Add an end frame & last frame & keyframe, video prompt \\
 & Change the reference images & reference images & keyframe, video prompt \\
edit image & Edit the keyframe & part of the keyframe & rest of the keyframe, video prompt \\
generate image & Regenerate the keyframe & keyframe and its prompt & video prompt \\
edit video & Edit the clip & appearance in the clip & rest of the clip \\
propagate frame edit & Propagate a frame edit & one frame, through the clip & rest of the clip \\
\bottomrule
\end{tabular}
\end{table*}

\subsection{Proposer}
The \emph{Proposer} proposes actions that correct the failures of a node, where each action makes one or more of the changes of \Cref{tab:supp_actions}.
It runs at temperature 0.7 and reads only text, namely the specification, how the node was made, and the evaluations of its clip and keyframe.
The answer of the \emph{Proposer} lists the failures of the node with their plausible causes, names the focus, and gives the actions.
Each action states the failures it targets, the cause it assumes, the changes it makes, and the tool, images, and prompt it uses.
The code checks that every action refers to listed failures and existing images, sends a failing answer back once, and keeps the first $k$ actions.
Every action ends in a new clip, and an action on the keyframe is followed by a clip generated from the new keyframe with the video prompt of its parent.
An action that regenerates the clip can make several of the first 3 changes of \Cref{tab:supp_actions} at once, for example a new video prompt with an end frame.
Every action except those that edit the clip reuses the seed of the parent clip, so that a child differs from its parent only in the inputs that the action changes.
An end frame is made by editing the keyframe of the parent with an instruction from the \emph{Proposer}.

\subsection{Selector}
The \emph{Selector} chooses which pending actions of the tree to execute at each step, and runs at temperature 1 with a medium thinking level.
It reads as text the video prompt and duration of the shot and the whole search so far.
For every node, it sees the parent, the failures, and the action that made the node, and for every failing criterion, the actions already aimed at it and whether it passes in the clips they made.
It also reads what the current step offers, namely the new nodes, the pending actions as the \emph{Proposer} wrote them, the number of actions it may select, and the number of clips left.
The answer of the \emph{Selector} first lists each distinct failure in the tree and marks those beyond repair.
It then states for every new node whether its action resolved the failure it targeted, and for every pending action whether an executed action already made the same change for the same failure.
It finally decides whether each pending action runs, waits, or is dropped, and ranks the actions that run, writing for every decision a one-sentence reason before the decision itself.
The pending actions of a node whose action did not resolve the failure it targeted are then dropped, which never applies to an initial node.
The selected actions are executed in parallel.
If the call fails after all retries, the first $b$ pending actions in the order of the tree are executed.

\subsection{Connector}
The \emph{Connector} keeps characters, objects, and places consistent across shots by updating the specification of the next shot after each shot is finalized.
An edited reference image is used by every later shot, and a new image stays available to later shots.
Its answer lists the new objects, lasting changes of state, and places that the clip shows and marks which ones later shots need, and then gives the new or edited reference images and the edits of the prompts of the next shot.
It runs at temperature 0 and reads the final clip, the script, the specifications of this shot and the later shots, and all reference images, including those it added after earlier shots.
The image of a new object is made by cropping its bounding box from the clip and redrawing the object alone on a white background.
The redrawing and the removal of people from the frame of a place both use Gemini 3.1 Flash Image.
An object whose bounding box is smaller than 250 pixels on its shorter side is too small to redraw and is described in the prompts of the next shot instead of receiving an image.
In the main run, the \emph{Connector} runs after each of the 90 shots that have a next shot and changes that shot after 46 of them.
Over these 90 shots, it makes 5 object images, 18 place images, and 3 edited reference images.
It also describes 11 objects in words.

\subsection{Planner}
The \emph{Planner} divides the script into shots and writes the specification of each shot.
It runs at temperature 1 and reads only the script and the descriptions of the characters.
Its first call divides the script into shots and gives each shot the part of the script it covers, its duration, its transition from the previous shot, and its characters.
Its second call, made once per shot, writes the keyframe prompt and the video prompt, where the keyframe shows the moment before the action begins.
In our 30 scripts every transition is a cut, and the durations range from 3 to 8 seconds.
The full prompts used by all agents are provided in~\Cref{sec:supp_prompts}.

\subsection{Cost}
The cost of a script is the sum over all its tool and agent calls, including calls whose clips are not returned, and a failed call costs nothing.
Every reused clip or search is counted as if it were run again, including the searches that the main run reuses from the run without the \emph{Connector}.
Gemini 3.8 Flash costs \$0.75 per 1M input tokens and \$3.75 per 1M output tokens, with thinking tokens billed as output.
Gemini 3.1 Flash Image costs \$0.07 per image, Gemini Omni 1.2 Flash \$0.07 per second of 720p video, and Runway Aleph~2 \$0.28 per second with a minimum of \$0.56.
For the tools we count only their outputs, since their inputs, a prompt with a few images, cost less than a cent per call.
The cost of every agent method includes the \emph{Planner}, whose 5 calls cost \$0.03 per script on average and make up the whole VLM cost of Single-pass.

\section{Evaluation Setup}
\label{sec:supp_eval}

\subsection{Dataset}
We take 30 scripts from the English records of MSAVBench~\cite{wei2026msavbench} that are in a realistic style and show human characters, leaving out records whose content is carried mainly by dialogue, singing, or on-screen graphics.
From each record we keep 4 consecutive shots, together with the passage at its start that describes the whole video.
Since none of our metrics evaluates audio, we remove the descriptions of audio from the prompts.
We also rewrite sentences that contradict another part of the script.
Most of them describe content that the stated framing of the shot cannot show, such as passersby's legs in an eye-level close-up of a face.
One reference image per character is generated with Gemini 3.1 Flash Image as a full-body view against a white background, and the same images are given to every method that accepts image references.
For evaluation, we annotate each shot with its characters, place, action, requested camera, and entities for Detection, and each script with its changes of state for State, and share these annotations across all methods.
We draft the script selection, the edits, and the annotations with Gemini 3.8 Flash, and then review and correct all of them by hand.

\subsection{Metrics}
Since no single benchmark measures every aspect of a multi-shot video, we take Detection, State, Plausibility, Interaction, Reference Face, DOVER, and MUSIQ from MSVBench~\cite{shi2026msvbench}, Character, Location, Action, Face, Scene, Subject, and Flicker from EntityBench~\cite{he2026entitybench}, and Camera from MSAVBench~\cite{wei2026msavbench}.
Detection, Action, Camera, Face, Scene, State, Plausibility, and Interaction are graded by a VLM.
The VLM grader is Gemini 3.8 Flash at temperature 0, and each VLM-graded score is the mean of 3 gradings.
We revise the grader prompts of these benchmarks, since the original graders give non-full scores to clips with no listed error, check only part of what a shot states, and sample motion at 1 frame per second.
All metrics are reported on a scale of 0 to 100 and averaged over the shots of a script and then over scripts.
The grader prompts will be released with our code.

\paragraph{Story-Video Alignment (SA).}
These metrics measure how faithfully each clip shows what its shot describes.
Detection measures whether the people and objects that the shot states appear in the clip in the stated number, and checks every such item, whereas the checklist of the original keeps only 3 to 7 per shot and ignores numbers.
Character and Location measure whether the annotated characters and place appear, as the fraction that Grounding DINO~\cite{liu2024grounding} and CLIP~\cite{pmlr-v139-radford21a} find in the clip, with characters matched to people one to one.
Action measures whether the clip shows the annotated action, which our grader checks step by step on the clip instead of on a grid of 6 frames.
Camera measures whether the clip follows the requested shot scale, angle, movement, and framing, as the fraction of them that it shows, and we implement it from the paper of MSAVBench since its code is not released.

\paragraph{Video Consistency (VC).}
These metrics measure whether characters and places keep their appearance within a shot and across the shots of a script.
Against the reference images, Reference Face measures whether each character keeps the face of its reference image, as their ArcFace~\cite{deng2019arcface} similarity.
Within a shot, Subject and Flicker, as defined in VBench~\cite{huang2024vbench}, measure whether the subject stays the same and the frames stay free of flicker, as the similarity of DINO~\cite{caron2021emerging} features across frames and the stability of pixels between frames.
Across shots, Face and Scene measure whether each character and each place look the same in different shots, which a VLM judges from the faces and from the fixed elements of the place.
State measures whether visible changes of state, such as a coat taken off, persist in later shots.
A script can lack a Face, Scene, or State value, for example when no character appears in more than one shot. 
Each of these metrics is therefore averaged over the scripts on which every method of a table has a value. 
In Table~1 of the main paper, these are 16 scripts for Face, 14 for Scene, and 18 for State.

\paragraph{Motion Quality (MQ).}
These metrics measure whether the motion in a clip is physically plausible, with Plausibility covering the bodies of the characters and Interaction the objects they handle.
Our grader watches the clip at 8 frames per second instead of 1 and lists errors such as limbs or objects that appear, vanish, or pass through each other.
The score is 5 without errors, 4 for 1 or 2 minor errors, 3 for 1 major error or 3 or more minor ones, and 2 otherwise, where an error is major when it is impossible in the real world.
We multiply this score by 20 to report it on the scale of 0 to 100.

\paragraph{Visual Quality (VQ).}
These metrics measure the quality of each clip as an image sequence, regardless of the script.
DOVER~\cite{wu2023exploring} scores its aesthetic and technical quality, and MUSIQ~\cite{ke2021musiq} the perceptual quality of its frames, with the frame normalization of the MSVBench code corrected, which divides the pixel values by 255 twice.

\section{Baselines}
\label{sec:supp_baselines}

\paragraph{Common setting.}
Every agent baseline receives the shot specifications written by our \emph{Planner}, namely the keyframe prompt, the video prompt, the duration, and the character references of each shot. 
The agent baselines use the same generation tools as ShotFix, Gemini 3.1 Flash Image for keyframes and Gemini Omni 1.2 Flash at 720p for clips.
Every component that a baseline runs on a language or vision-language model, such as a critic, a prompt writer, or an evaluator, runs on Gemini 3.8 Flash. 
Each baseline otherwise keeps its own evaluation, correction, and selection procedures, as well as the temperature its paper or released code sets for its model calls, or the API default where neither sets one.
If a tool call fails, for example because the model refuses the request, it is retried up to 2 more times.

\paragraph{HoloCine.}
Unlike the agent baselines, HoloCine~\cite{meng2026holocine} is a single text-to-video model that generates all shots of a multi-shot video in one pass.
It takes no reference images or keyframes, and we therefore give it the original script instead of the shot specifications written by our \emph{Planner}.
HoloCine reads one prompt that consists of a global caption, which describes the whole video and its characters, and one caption per shot, with a marker between consecutive shot captions that indicates a cut.
Since the text encoder reads at most 512 tokens, every shot caption is condensed by an LLM to fit this limit while keeping its content, and the condensed captions contain 51\% of the words of the original text on average.
We run its released full-attention checkpoint, built on Wan2.2-T2V-A14B~\cite{wan2025wan}, at 832$\times$480 and 15 frames per second, with 50 sampling steps and its default negative prompt.
From our \emph{Planner}, HoloCine receives only the duration of each shot.
The model takes the number of frames of the video and the frames at which the shots change, and we set them so that each shot lasts as long as the \emph{Planner} specifies, within 0.3 seconds.
HoloCine is trained on videos of 241 frames, whereas the videos generated for our scripts have 257 to 437 frames, or 17 to 29 seconds, and thus exceed the training length in every script.
Since our metrics are computed per shot, each video is split at these frames for evaluation.

\paragraph{Single-pass.}
Single-pass generates each shot once and applies no evaluation or correction.
For each shot, it generates one keyframe from the keyframe prompt and the character references of the shot, and then one clip from that keyframe and the video prompt, both with seed 42.
Its only VLM cost is therefore that of the \emph{Planner}.

\paragraph{ViMax.}
ViMax~\cite{huang2026vimax} is an agentic pipeline for multi-shot video generation that keeps the shots consistent by grouping them by camera position and generating the first frame of each shot from earlier frames of the same or a related camera.
We follow its released code and prompts.
From our \emph{Planner}, ViMax receives the keyframe prompt as the description of the first frame of each shot, the video prompt, the duration, and the characters that appear.
ViMax then generates the keyframes with its own steps, which assign a camera to each shot and take earlier frames of related cameras as references.
Whenever ViMax generates a frame with the image model, it generates 2 candidates, and a VLM keeps the one that better matches the character references and the frame description.
It also decides whether a shot changes enough to need a last frame, and the clip of such a shot is generated from both its first and last frames.
Our reference images serve as the front views of the characters, and ViMax generates their side and back views with its own prompts.
ViMax applies no correction after a clip is generated.

\paragraph{AniMaker.}
AniMaker~\cite{shi2025animaker} is a multi-agent framework for animated storytelling that generates several candidate clips per shot and chooses among them with a Monte Carlo tree search guided by its own evaluator, AniEval.
We follow its released code and prompts.
Since our scripts are in a realistic style, we change its rules for the video prompt to ask for a realistic style instead of 3D animation.
From our \emph{Planner}, AniMaker receives the keyframe prompt, the video prompt, and the duration of each shot, and every clip starts from the keyframe of the Single-pass clip.
For each shot, a VLM rewrites the video prompt into 3 image-to-video prompts, one for each of 3 candidate clips.
Except at the last shot, each candidate then receives one clip of the next shot as a look-ahead.
Besides scoring each clip, AniEval scores how smoothly one clip continues into the next.
AniMaker keeps the candidate with the highest sum of its own score, the score of its look-ahead clip, and the continuity score between the two.
The look-ahead clip of the kept candidate becomes one of the candidates of the next shot.
AniMaker is evaluated on 29 scripts, since for one shot of the remaining script the VLM refuses every call that writes a video prompt.

\paragraph{VQQA.}
VQQA~\cite{song2026vqqa} is an agent that refines a generated video by asking questions about it, answering them with a VLM, and rewriting the video prompt from the answers.
It has no released code, and we implement it from its paper with the prompts of its appendix.
VQQA starts from the Single-pass clip and keeps its keyframe fixed, and only the video prompt is refined.
In each round, the VLM scores the current clip from 0 to 100 against the original video prompt, the keyframe, and the character references.
VQQA stops when a clip scores 100, when the best score has not improved for 3 rounds, or after 4 refinements, and returns the clip with the highest score.
Otherwise, the VLM asks questions about the clip and answers each with a score from 0 to 100.
The questions ask whether the clip follows the current video prompt, whether its visual quality is good, and whether it stays faithful to the keyframe and the character references.
From these questions and answers and those of earlier rounds, the VLM rewrites the video prompt, and a new clip is generated from the same keyframe with a new seed.
Since Gemini 3.8 Flash otherwise scores every clip at about 75 or below regardless of its flaws, we add an instruction to use the whole scale to the scoring calls.

\paragraph{EvoState.}
EvoState~\cite{yin2026closed} is an agent that keeps a memory of the states of characters and objects across shots and generates the keyframe of each shot from the states in this memory.
It has no released code, and we implement it from its paper with the prompts of its appendix.
From our \emph{Planner}, EvoState receives the keyframe prompt, the video prompt, and the duration of each shot, and its memory starts from our reference images.
For each shot, the VLM retrieves the matching states from the memory, and up to 3 keyframes are generated from them.
The VLM accepts a keyframe when it shows the right number of main characters, their appearance matches the retrieved states, and the setting matches the keyframe prompt.
When the number of main characters is wrong, the keyframe is generated again from the same prompt with a new seed.
When a character, a prop, or the setting does not match its intended state, the VLM rewrites the keyframe prompt to name the required state, and the states are retrieved again before the next keyframe.
When none of the 3 keyframes is accepted, the one that matches best is kept.
The VLM then rewrites the video prompt to match the chosen keyframe, and a single clip is generated without correction.
After each clip, the VLM updates the memory from frames of the clip and rewrites the keyframe prompt of the next shot.
EvoState is evaluated on 29 scripts, since the video model refuses the first shot of the remaining script for every seed.
This script differs from the one that AniMaker misses, so the 2 rows average over different sets of 29 scripts.

\paragraph{Ablation variants.}
The variants of Tables~2 and~3 of the main paper use the same \emph{Planner}, \emph{Evaluator}, and tools as ShotFix and run without the \emph{Connector}.
Each refinement variant also keeps the budget of 12 clips, the stopping rule, and the choice of the final clip described in \Cref{sec:supp_search}.
\begin{itemize}
\item \textbf{Best-of-$N$ sampling} generates $N$ clips per shot without correcting any of them and returns the one with the highest \emph{Evaluator} score.
Its clips differ only in their seeds, 42, 43, 44, and so on, and its first clip is therefore the Single-pass clip and its first 3 the initial clips of ShotFix.
Best-of-12 skips its last 9 clips when one of the first 3 is complete, which leaves its result unchanged.
\item \textbf{Sequential refinement} starts from the Single-pass clip and corrects the current clip up to 11 times.
Unlike in ShotFix, the \emph{Proposer} gives a single action and also reads every earlier correction of the chain with its \emph{Evaluator} score, its failures, and whether it was kept.
The corrected clip replaces the current one when its \emph{Evaluator} score is not lower.
\item \textbf{Parallel refinement} runs sequential refinement, with its single-action \emph{Proposer}, from each of the 3 initial clips of ShotFix, with up to 3 corrections per chain.
\item \textbf{Score-based selection} replaces the \emph{Selector} with \emph{Evaluator} scores.
At each step, it executes all actions proposed for its kept clips, as many as the budget allows, and keeps only the 3 new clips with the highest scores.
It shares the initial clips, the \emph{Proposer} answers, and the identical corrections with ShotFix, and the two therefore differ only in which actions are executed.
\end{itemize}

\section{Additional Analysis}
\label{sec:supp_additional}

\begin{table}[t]
\centering
\caption{
Variants of the search, without the \emph{Connector}.
Clips is the number of clips generated per shot, Rounds is as in Table~2 of the main paper, and Cost is the cost per script of the tools plus that of the agents.
The row marked $^\ast$ is Parallel refinement of Table~2 of the main paper, which gives a single action per node and corrects 3 separate chains.
Across-shot VC is averaged over the same scripts as in Table~1 of the main paper.
}
\label{tab:supp-params}
\resizebox{\linewidth}{!}{
\begin{tabular}{@{}ccccccccccc@{}}
\toprule
$\boldsymbol{n}$ & $\boldsymbol{k}$ & $\boldsymbol{b}$ & $\boldsymbol{B}$ & \textbf{SA} & \textbf{VC} & \textbf{MQ} & \textbf{VQ} & \textbf{Clips} & \textbf{Rounds} & \textbf{Cost (\$)} \\
\midrule
\rowcolor{blue!15} 3 & 3 & 3 & 12 & 89.4 & 94.6 / 70.2 & 88.1 & 71.6 & 6.6 & 2.3 & 11.93 + 1.43 \\
1 & 3 & 3 & 12 & 87.6 & 94.6 / 69.3 & 87.9 & 71.5 & 4.8 & 2.6 & 8.50 + 1.05 \\
3 & 1$^\ast$ & 3 & 12 & 89.0 & 94.6 / 69.7 & 87.9 & 71.5 & 6.5 & 2.2 & 11.62 + 1.11 \\
3 & 3 & 1 & 12 & 89.3 & 94.6 / 69.1 & 88.0 & 71.6 & 6.1 & 4.2 & 11.08 + 1.54 \\
3 & 3 & 6 & 12 & 89.5 & 94.8 / 69.7 & 88.3 & 71.7 & 7.0 & 1.9 & 12.67 + 1.30 \\
\midrule
3 & 3 & 3 & 18 & 89.2 & 94.7 / 70.8 & 87.7 & 71.4 & 7.4 & 2.7 & 13.44 + 1.79 \\
3 & 3 & 3 & 24 & 89.6 & 94.7 / 68.7 & 88.2 & 71.4 & 8.8 & 3.1 & 15.85 + 2.16 \\
\bottomrule
\end{tabular}
}
\end{table}

\subsection{Variants of the Search}
\label{sec:supp_params}
We vary one search parameter at a time from the default setting of $n=3$, $k=3$, $b=3$, and $B=12$.
Each variant runs once on the 30 scripts without the \emph{Connector} and shares the initial clips of the default setting unless it changes $n$.
Where a variant takes a step that an earlier run has already taken, it reuses the \emph{Proposer} answer and the clip of that run.
\Cref{tab:supp-params} gives the results.

\paragraph{Number of initial clips $n$.}
This variant tests whether the search needs several initial clips.
With $n=1$, the search starts from the Single-pass clip alone and costs \$9.55 instead of \$13.36 per script.
Its SA, however, falls by 1.8 points.
With $n=3$, the returned clip comes from the second or third initial clip in 60 of the 120 shots, either as it is or after corrections.
Several initial clips thus give the search more starting points, at a higher cost.

\paragraph{Proposed actions per node $k$.}
This comparison tests the search against refinement with a single action per node. 
The row marked $^\ast$ gives Parallel refinement of Table 2 of the main paper, which proposes 1 action per node and corrects each of the 3 initial clips in its own chain, up to 3 times.
When a correction lowers the \emph{Evaluator} score, the chain keeps the earlier clip and corrects it again, and its \emph{Proposer} reads the earlier corrections of the chain before it proposes the next one. 
With the same budget of 12 clips per shot, it is 0.4 points lower in SA and no higher in any other metric, at \$0.63 less per script. 
The search over one tree thus reaches a slightly higher SA than 3 separate chains at the same budget.

\paragraph{Executed actions per step $b$ and clip budget $B$.}
These variants test how the actions executed per step and the clip budget affect SA, clips, and rounds.
The search with $B=24$ continues the default search on the 34 shots that end without a complete clip, and the search with $B=18$ is the same search stopped at its 18th clip.
SA stays within 0.2 points of the default setting for every value of $b$ and $B$.
Executing 1 action per step generates fewer clips but nearly doubles the rounds and with them the time, while executing 6 saves rounds but generates more clips.
Raising the budget to $B=24$ adds clips, rounds, and \$4.65 per script.
As Figure~3 of the main paper shows, SA already reaches 89.1 at 6 clips and changes little beyond.
The default of $b=3$ and $B=12$ thus reaches the SA of these variants with a moderate number of clips and rounds.

\subsection{Analysis of the Search}
\label{sec:supp_analysis}
We analyze the search of ShotFix without the \emph{Connector}, namely which failures it can and cannot correct and where its cost goes.
The failures and their outcomes are those that the \emph{Evaluator} reports, since the search acts on them.
Each correction aims at one main failure of its parent, its target, and also carries a fix for each other failure with a clear cause.
A correction resolves its target when the \emph{Evaluator}'s text on the targeted sub-criterion no longer describes the failure in the new clip, which we judge with Gemini 3.8 Flash.

\paragraph{Failures of the initial clips.}
This part examines which failures the search starts from.
Of the 360 initial clips, 3 fail to generate.
Of the other 357, 68\% fail prompt following, 25\% motion quality, and at most 16\% each of the other criteria, where a clip can fail several criteria.
Within prompt following, the failures that the \emph{Proposer} names most often concern the actions and the camera motion.
An initial clip already passes every criterion in 55 of the 120 shots, and the search corrects the other 65.

\begin{table}[t]
\centering
\caption{
Corrections grouped by their target, without the \emph{Connector}.
Other covers the remaining sub-criteria.
Resolved, New, and Complete are percentages of the corrections in each row.
Resolved is computed over the 430 corrections whose target names a sub-criterion, which leaves out 4 corrections in Other.
}
\label{tab:supp-fix}
\resizebox{\linewidth}{!}{
\begin{tabular}{@{}lllrrrr@{}}
\toprule
\textbf{Part} & \textbf{Criterion} & \textbf{Sub-criterion} & \textbf{Corrections} & \textbf{Resolved} & \textbf{New} & \textbf{Complete} \\
\midrule
Clip & Prompt following & Actions & 210 & 19\% & 28\% & 10\% \\
Clip & Prompt following & Camera motion & 76 & 33\% & 41\% & 5\% \\
Clip & Intra-shot consistency & Objects & 13 & 62\% & 31\% & 8\% \\
Clip & Motion quality & Completion & 8 & 50\% & 38\% & 12\% \\
Keyframe & Prompt following & Subjects & 34 & 50\% & 29\% & 6\% \\
Keyframe & Prompt following & Placement & 22 & 50\% & 36\% & 14\% \\
Keyframe & Prompt following & Composition & 17 & 76\% & 18\% & 6\% \\
\multicolumn{3}{@{}l}{Other} & 54 & 64\% & 48\% & 11\% \\
\midrule
\multicolumn{3}{@{}l}{All} & 434 & 35\% & 33\% & 9\% \\
\bottomrule
\end{tabular}
}
\end{table}

\paragraph{Outcomes of the corrections.}
This part examines how often a correction resolves the failure it targets.
\Cref{tab:supp-fix} groups the 434 corrections by their target.
Resolved is the percentage of corrections that resolve their target, New the percentage that turn a passing criterion of the parent into a failure, and Complete the percentage whose new clip passes every criterion.
These outcomes depend on both the proposed action and the tool that executes it.
Failures of the actions and the camera motion are the most frequent targets and the hardest to resolve.
Failures of the keyframe are resolved more often, in 50\% to 76\% of their corrections.
The actions and the camera motion, which appear only in the generated clip and not in the keyframe, thus limit the search the most.
A third of the corrections introduce a new failure, and only 9\% yield a complete clip.
Trying several corrections per shot still lets the search reach a complete clip in 31 of the 65 shots it corrects.

\paragraph{Shots without a complete clip.}
This part examines the shots in which the search finds no complete clip.
Of the 65 shots that the search corrects, 34 end without a complete clip.
In 31 of these shots, the search uses up its budget of 12 clips, and in the other 3, no proposed action is left.
The final clip of these 34 shots almost always fails prompt following, mostly on the actions or the camera motion as the \emph{Proposer} names them.
In 22 of the 34 shots, the same criterion fails in every clip of the tree, although the search tries both changes of the keyframe and new generations of the clip.
The benchmark also scores these 34 shots lower in Action and Camera than the shots that end with a complete clip.
Doubling the budget to $B=24$ completes 12 of the 34 shots, including 8 of the 22 shots in which one criterion fails in every clip.
Most failures that remain thus persist over many corrections, and a larger budget removes only some of them.

\paragraph{Cost and time.}
This part examines where the cost and the time of the search go.
Generating keyframes and clips accounts for 89.3\% of the \$13.36 per script.
The agents account for the other 10.7\%, with 6.3\% for the \emph{Evaluator}, 4.1\% for the \emph{Proposer} and the \emph{Selector}, and 0.2\% for the \emph{Planner}.
At the median, a clip takes 44 seconds to generate and a keyframe about 10 seconds.
The search generates the clips of each round in parallel, starting with the 3 initial clips.
The time of a shot thus depends on its number of rounds, 2.3 on average in \Cref{tab:supp-params}, rather than on its number of clips.

\begin{table}[t]
\centering
\caption{
Open-source models, without the \emph{Connector}. 
Open denotes Qwen3.8-27B for agents and Qwen-Image-2.1 and MiniMax H3 for tools, and $\dagger$ keeps the \emph{Evaluator} on Gemini 3.8 Flash. 
Across-shot VC is averaged over the same scripts as in Table~1 of the main paper.
Cost is the cost per script of the tools plus that of the agents, counting only the Gemini models.
The best and second-best results within each group of tools are in bold and underlined, respectively.
}
\label{tab:supp-open}
\resizebox{\linewidth}{!}{
\begin{tabular}{@{}lllccccc@{}}
\toprule
\textbf{Method} & \textbf{Agents} & \textbf{Tools} & \textbf{SA} & \textbf{VC} & \textbf{MQ} & \textbf{VQ} & \textbf{Cost (\$)} \\
\midrule
Single-pass & -- & Gemini & 86.4 & 94.5 / 71.4 & 85.1 & \underline{71.7} & 1.88 + 0.03 \\
Best-of-3 & Gemini & Gemini & 87.5 & \underline{94.6} / 71.7 & 87.2 & \underline{71.7} & 5.60 + 0.33 \\
\rowcolor{blue!15} ShotFix & Gemini & Gemini & \textbf{89.4} & \underline{94.6} / 70.2 & \textbf{88.1} & 71.6 & 11.93 + 1.43 \\
Best-of-3 & Open & Gemini & 87.1 & \underline{94.6} / 69.6 & 85.1 & \textbf{71.8} & 5.60 + 0.03 \\
ShotFix & Open & Gemini & 87.5 & \textbf{94.7} / \underline{72.7} & 86.1 & \textbf{71.8} & 5.99 + 0.03 \\
ShotFix & Open$^\dagger$ & Gemini & \underline{88.9} & \textbf{94.7} / \textbf{72.8} & \underline{88.0} & 71.6 & 11.26 + 0.83 \\
\midrule
Single-pass & -- & Open & 87.3 & \textbf{95.1} / 78.0 & 87.3 & \textbf{70.1} & 0.00 + 0.03 \\
Best-of-3 & Gemini & Open & \underline{87.6} & \underline{94.9} / \textbf{81.0} & \underline{88.2} & 69.8 & 0.00 + 0.34 \\
ShotFix & Gemini & Open & \textbf{89.0} & \underline{94.9} / \underline{79.2} & \textbf{89.0} & \underline{70.0} & 0.00 + 2.19 \\
\bottomrule
\end{tabular}
}
\end{table}

\subsection{Open-Source Models}
\label{sec:supp_open}
We replace either the agents or the tools of ShotFix with open-source models and keep the other part on the Gemini models.
The open-source agents run on Qwen3.8-27B~\cite{qwen38}, and the open-source tools are Qwen-Image-2.1~\cite{qwen2026image21} for keyframes and MiniMax H3~\cite{minimax2026h3} for clips.
The open-source agents use the same prompts and settings as the Gemini agents, and Qwen3.8-27B runs with vLLM~\cite{kwon2023efficient} at a medium reasoning effort.
The \emph{Planner} stays on Gemini 3.8 Flash in every setting, and every method therefore starts from the same plans.
Every ShotFix run in this section is without the \emph{Connector}, and the cost counts only the calls to the Gemini models, since we run the open-source models on our own GPUs.
\Cref{tab:supp-open} groups the rows by the tools and starts each group with Single-pass, which uses no agent besides the \emph{Planner}.
Each ShotFix run is compared with Single-pass and with Best-of-3 sampling, which picks one of the same 3 initial clips by the same \emph{Evaluator} without correcting it.

\paragraph{Open-source agents.}
This setting tests whether the search still improves the video when its agents run on an open-source model.
The keyframes and clips come from the Gemini models, and we run ShotFix in 2 settings.
One runs the \emph{Evaluator}, the \emph{Proposer}, and the \emph{Selector} all on Qwen3.8-27B.
The other, marked $\dagger$, runs only the \emph{Proposer} and the \emph{Selector} on Qwen3.8-27B and keeps the \emph{Evaluator} on Gemini 3.8 Flash.
When every agent runs on Qwen3.8-27B, ShotFix scores about 1 point above Single-pass in SA and MQ, but about 2 points below ShotFix on Gemini 3.8 Flash.
Its \emph{Evaluator} finds a complete clip among the 3 initial clips in 111 of the 120 shots, which leaves only 9 shots for the search, against 65 with the \emph{Evaluator} on Gemini 3.8 Flash.
The final clip therefore equals that of Best-of-3 sampling with the same \emph{Evaluator} in 111 of the 120 shots.
The setting marked $\dagger$ instead raises SA by 2.5 points and MQ by 2.9 points over Single-pass, and by 1.4 and 0.8 points over Best-of-3 sampling with the same \emph{Evaluator}, and stays within 0.5 points of ShotFix on Gemini 3.8 Flash in both.
The \emph{Proposer} and the \emph{Selector} thus work on an open-source model, whereas the open-source \emph{Evaluator} reports few failures and leaves little for the search to correct.

\paragraph{Open-source tools.}
This setting tests whether ShotFix still improves the video when the keyframes and clips come from open-source models and every agent runs on Gemini 3.8 Flash.
The open-source tools first change the baselines.
Against the Gemini tools, Single-pass and Best-of-3 sampling keep a similar SA and gain in VC and MQ, but lose in VQ.
Their across-shot VC rises the most, by 7 to 9 points, almost entirely through Scene, whose grader finds the place of a script more consistent across shots.
The \emph{Evaluator} finds a complete initial clip in only 26 of the 120 shots, against 55 with the Gemini tools, and the search therefore runs on 94 shots.
Part of this difference in complete initial clips comes from the duration, since we pass the planned length to MiniMax H3, which rounds it up to its frame grid and makes a clip planned for 6 seconds 6.58 seconds long.
ShotFix raises SA by 1.4 points and MQ by 0.8 points over Best-of-3 sampling with the same tools and keeps VQ and within-shot VC at the level of both baselines.
Its across-shot VC lies between those of the 2 baselines, and its SA is only 0.4 points below that of ShotFix with the Gemini tools.
ShotFix thus also improves the video when the keyframes and clips come from open-source models.

\section{Human Evaluation}
\label{sec:supp_human}
\paragraph{Setting.}
This study tests whether human raters also prefer the videos of ShotFix to those of the baselines.
We compare ShotFix with Best-of-12 sampling, ViMax, and EvoState.
Best-of-12 sampling spends the budget on more samples instead of corrections.
ViMax applies no correction, and EvoState corrects its keyframes and reaches the highest across-shot VC among the baselines.
We ask 10 graduate students who are not involved in this work to compare the 4 methods on 10 scripts chosen at random from the 29 scripts on which EvoState finishes.
For each script, the participant reads the script, with the text of each shot, and sees the videos of the 4 methods, labeled only A to D in a shuffled order.
The participant ranks the 4 methods from 1 to 4 on the first 3 criteria below separately for each shot, and on the last 2 for the whole video.
\begin{itemize}
\item \textbf{Prompt following} asks whether the shot shows what its part of the script describes.
\item \textbf{Reference consistency} asks whether each character looks like its reference image.
\item \textbf{Motion quality} asks whether the motion is natural and free of artifacts.
\item \textbf{Inter-shot consistency} asks whether characters, places, and object states stay the same across shots, except where the script changes them.
\item \textbf{Overall alignment} asks whether the video tells the story of the script.
\end{itemize}
ShotFix and Best-of-12 sampling return the same clip in 9 of the 40 shots.
In these shots, the 2 methods tie and both receive the average of the 2 places they take, for example 1.5 for places 1 and 2.
Participation is voluntary and unpaid, every participant gives informed consent, and only aggregated results without names are reported.

\begin{table}[t]
\caption{Mean rank of each method, where 1 is the best and 4 the worst. The last row gives Kendall's $W$ among the 10 participants.
The best and second-best mean ranks are in bold and underlined, respectively.}
\label{tab:supp-human}
\centering
\resizebox{\linewidth}{!}{%
\begin{tabular}{@{}lccccc@{}}
\toprule
\textbf{Method} & \textbf{\begin{tabular}[b]{@{}c@{}}Prompt\\following $\downarrow$\end{tabular}} & \textbf{\begin{tabular}[b]{@{}c@{}}Reference\\consistency $\downarrow$\end{tabular}} & \textbf{\begin{tabular}[b]{@{}c@{}}Motion\\quality $\downarrow$\end{tabular}} & \textbf{\begin{tabular}[b]{@{}c@{}}Inter-shot\\consistency $\downarrow$\end{tabular}} & \textbf{\begin{tabular}[b]{@{}c@{}}Overall\\alignment $\downarrow$\end{tabular}} \\
\midrule
Best-of-12 sampling & \underline{2.46} & \underline{2.39} & \underline{2.43} & \underline{2.51} & \underline{2.51} \\
ViMax & 2.73 & 2.77 & 2.63 & 2.65 & 2.72 \\
EvoState & 2.87 & 2.81 & 2.85 & 3.01 & 2.97 \\
\rowcolor{blue!15} ShotFix & \textbf{1.94} & \textbf{2.04} & \textbf{2.09} & \textbf{1.83} & \textbf{1.80} \\
\midrule
Kendall's $W$ $\uparrow$ & 0.30 & 0.24 & 0.31 & 0.31 & 0.33 \\
\bottomrule
\end{tabular}%
}
\end{table}

\begin{figure}[t]
\centering
\includegraphics[width=\linewidth]{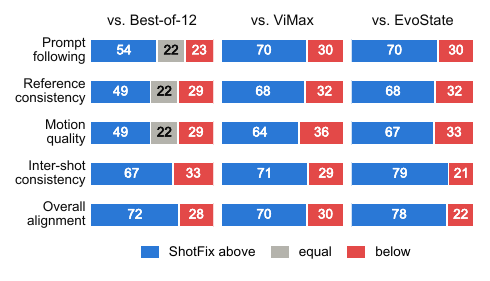}
\caption{Percentage of rankings where ShotFix ranks above, equal to, or below each baseline.}
\label{fig:supp-human}
\end{figure}

\paragraph{Results.}
\Cref{tab:supp-human} gives the mean rank of each method, and \Cref{fig:supp-human} compares ShotFix with each baseline.
ShotFix receives the best mean rank on all 5 criteria, and Best-of-12 sampling the second best.
The gap in mean rank is largest on the 2 criteria of the whole video, where participants rank ShotFix above each baseline in 67\% to 79\% of the comparisons.
On the 3 criteria of each shot, they rank ShotFix above EvoState and ViMax in 64\% to 70\% of the comparisons.
Against Best-of-12 sampling, 22\% of these comparisons are ties, which come from the 9 shared clips.
On the other 31 shots, participants rank ShotFix above Best-of-12 sampling in 70\% of the comparisons on prompt following and in 63\% on reference consistency and motion quality.
Individual rankings vary, with a Kendall's $W$ between 0.24 and 0.33 among the 10 participants against 0.10 for random rankings.
Still, ShotFix receives the best mean rank over all rankings from 9 of the 10 participants and on 8 of the 10 scripts.
The preference for ShotFix thus holds on every criterion and for most participants and scripts.

\section{Qualitative Results}
\label{sec:supp_qual}

\begin{figure*}[p]
\centering
\includegraphics[width=\linewidth]{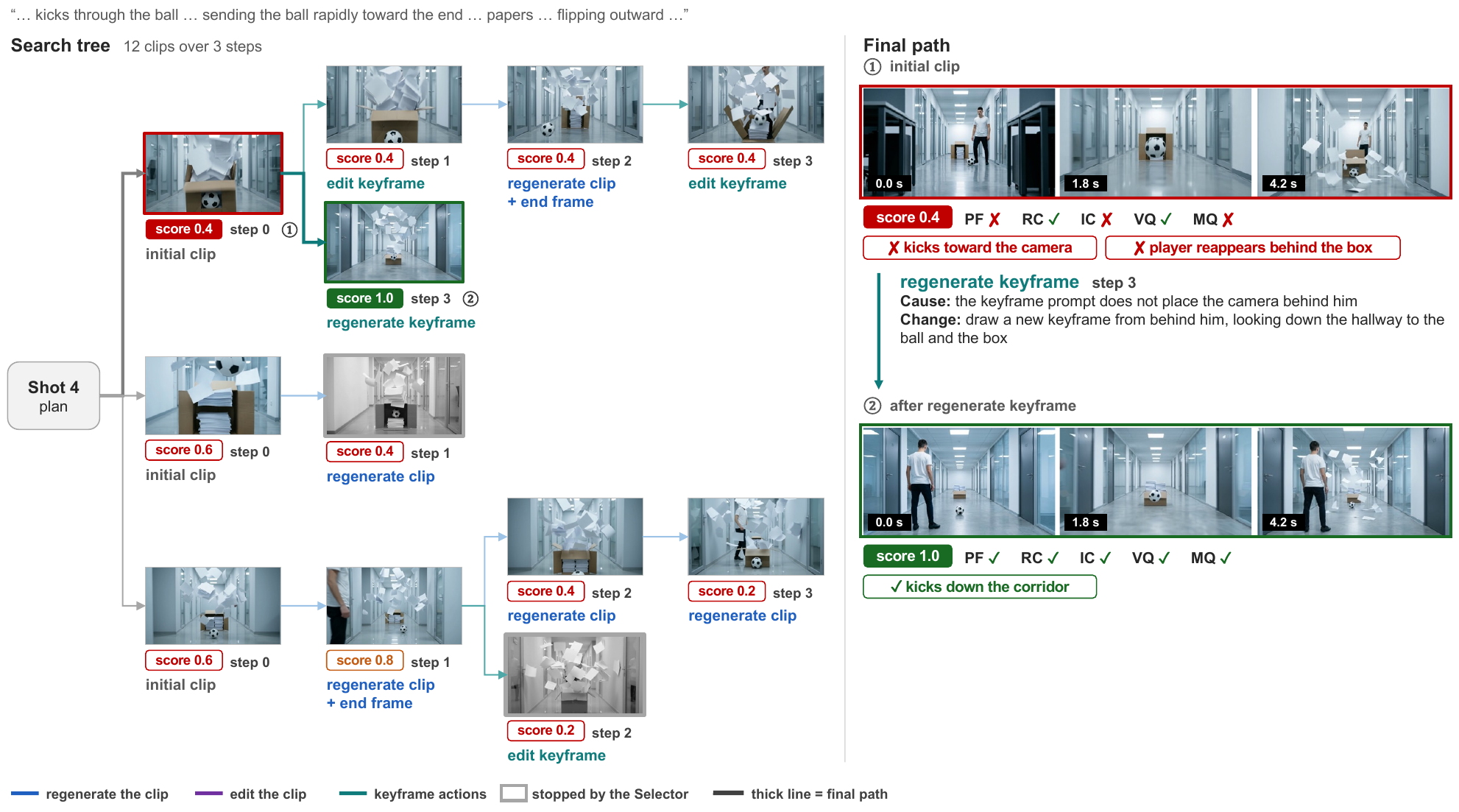}
\caption{Search tree of a shot in which the man kicks the ball down the hallway into a box.}
\label{fig:supp-tree-19}

\vspace{1.5em}

\includegraphics[width=\linewidth]{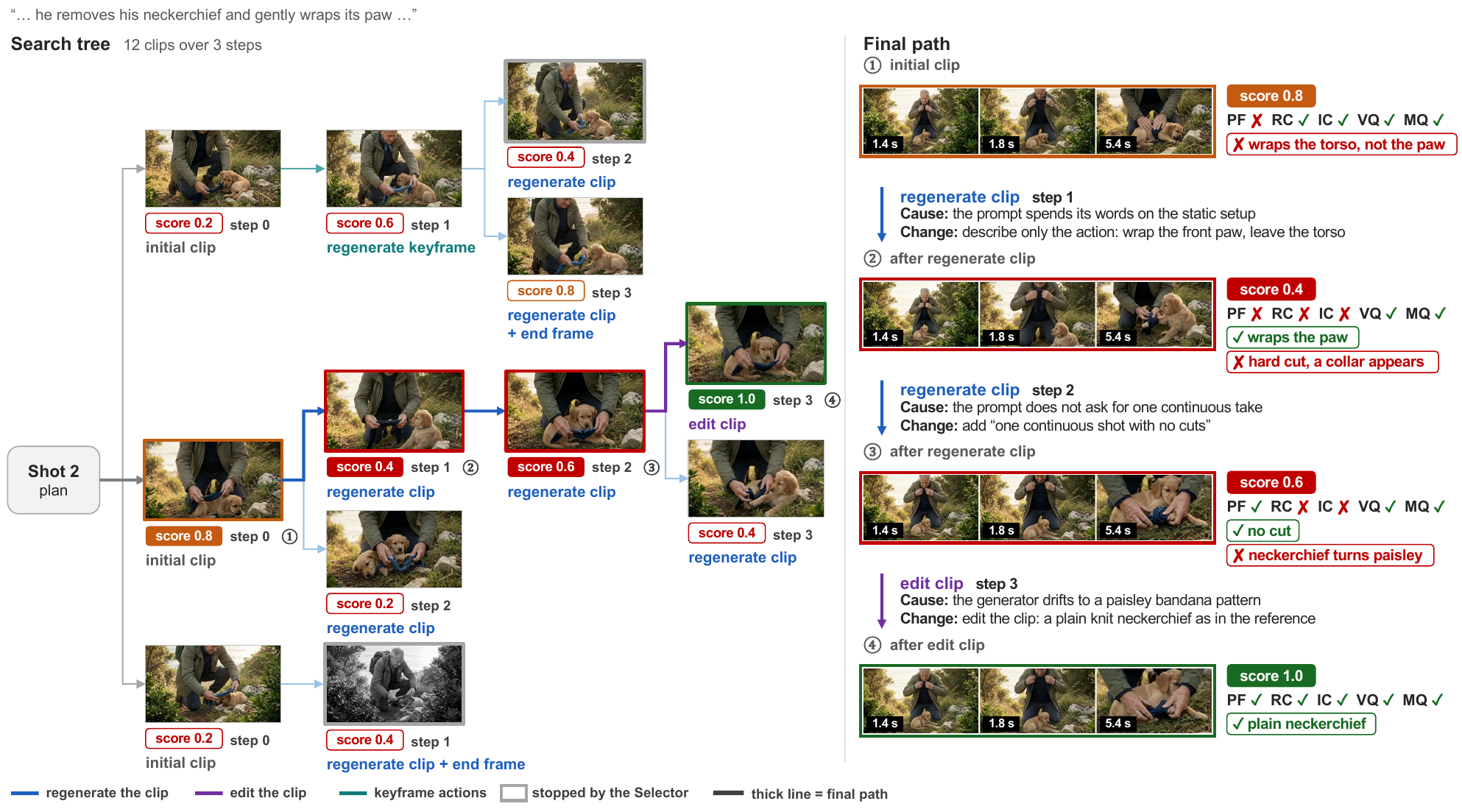}
\caption{Search tree of a shot in which the man wraps the puppy's paw with his neckerchief.}
\label{fig:supp-tree-66}
\end{figure*}

\begin{figure*}[p]
\centering
\includegraphics[width=\linewidth]{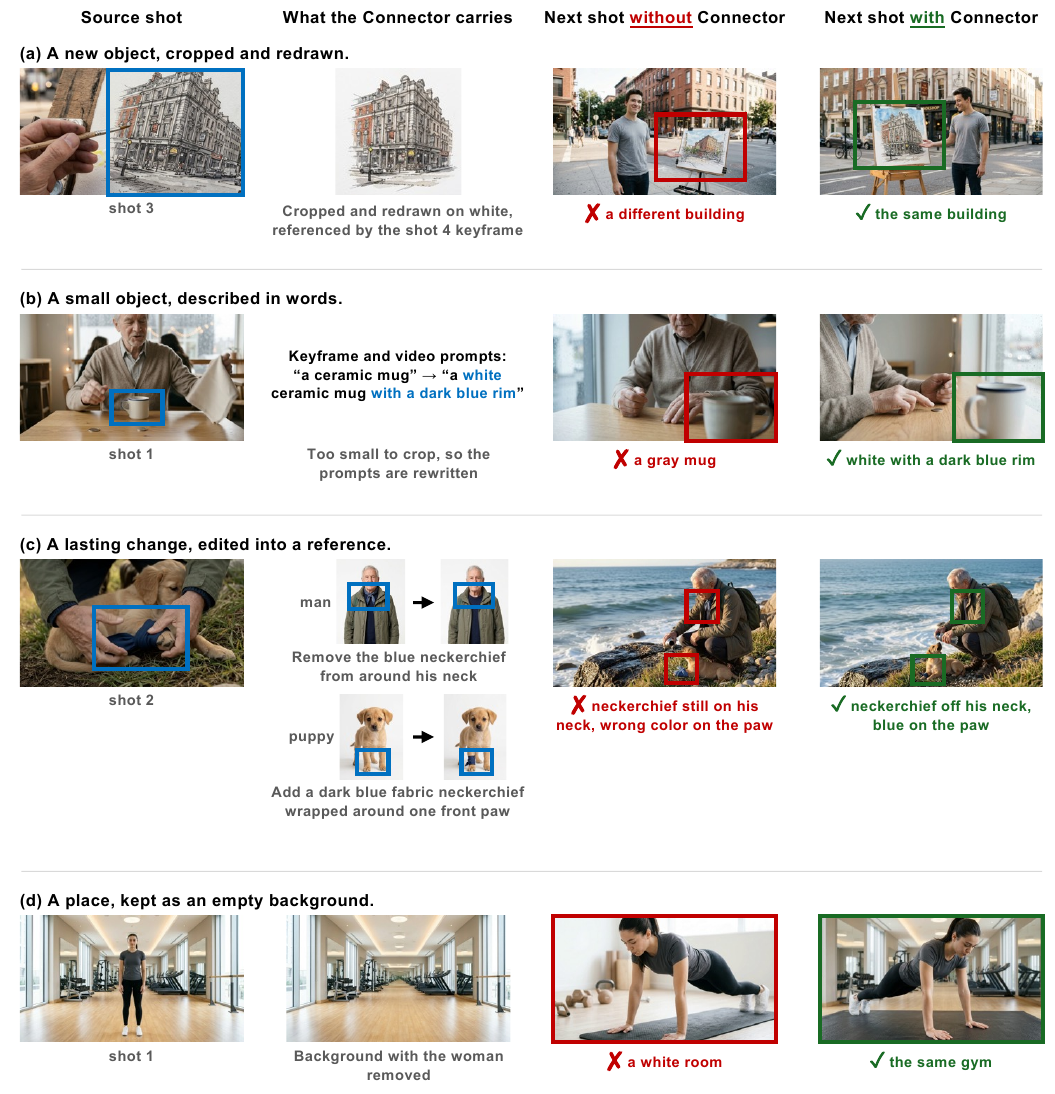}
\caption{
What the \emph{Connector} carries to the next shot. 
Each row shows the source shot, what is carried, and the next shot without and with the \emph{Connector}. 
Blue boxes mark what is carried, and red and green boxes mark where the next shots differ.
}
\label{fig:supp-connector}
\end{figure*}

\begin{figure*}[p]
\centering
\includegraphics[width=\linewidth]{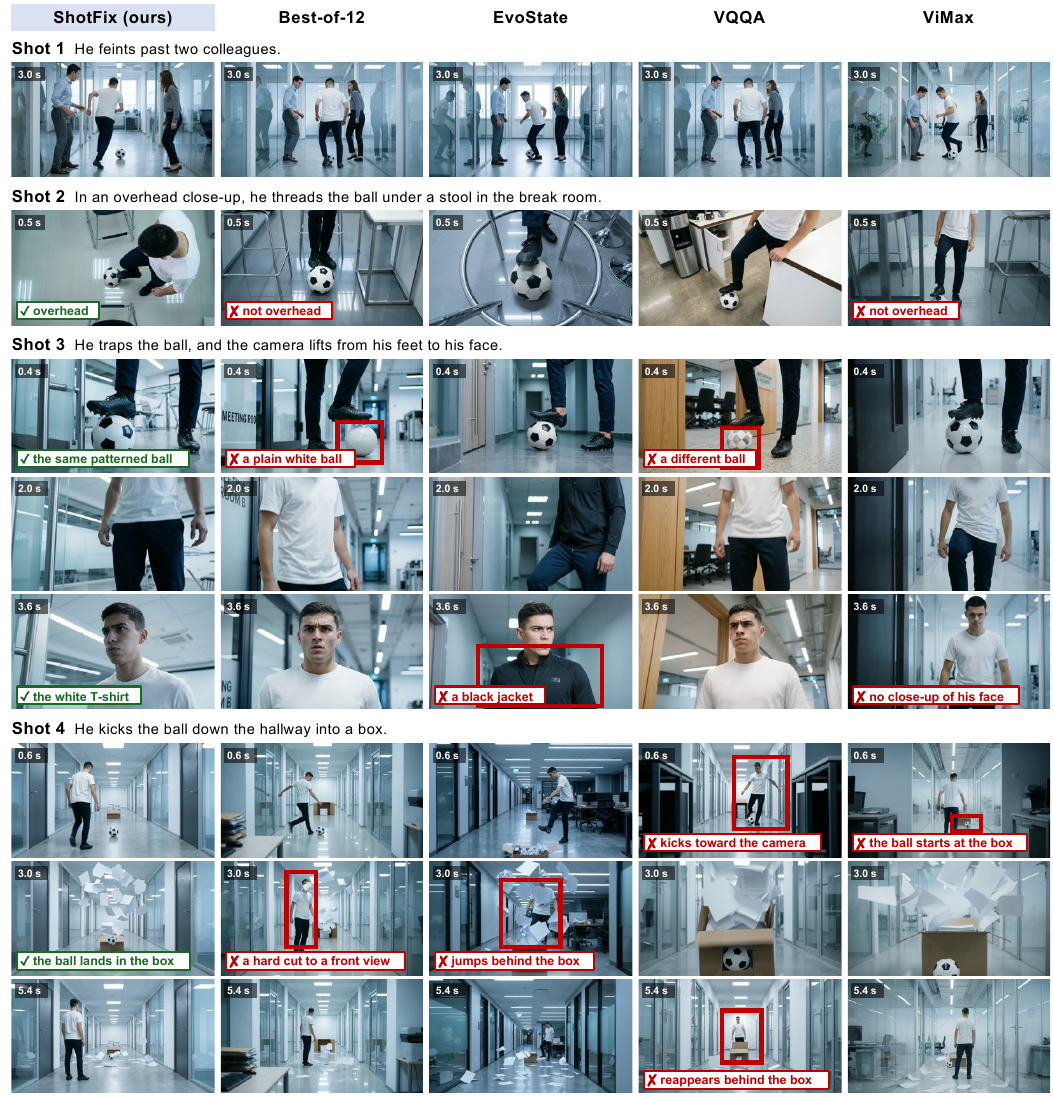}
\caption{
Videos of ShotFix and 4 other methods for a script in which a man dribbles a ball through an office. 
Shots 1 and 2 show one frame each, and shots 3 and 4 three frames each. 
Labels mark failures visible in the frames.
}
\label{fig:supp-compare}
\end{figure*}

\subsection{Search Trees}
\label{sec:supp_trees}
\Cref{fig:supp-tree-19,fig:supp-tree-66} show how the search corrects a shot.
The left side shows the whole tree, which starts from 3 initial clips and runs 3 actions per step, and the right side shows the final path with the \emph{Proposer}'s cause and change for each action.
In \Cref{fig:supp-tree-19}, none of the 6 clips made in steps 1 and 2 is complete.
At step 3, the search returns to the lowest-scoring initial clip, in which the man kicks toward the camera.
Editing its keyframe had failed at step 1, but regenerating the keyframe from behind him completes the shot.
In \Cref{fig:supp-tree-66}, each action removes the failure it targets but can add another.
Rewriting the prompt wraps the paw instead of the torso but adds a hard cut, and the \emph{Selector} keeps this clip although its score falls from 0.8 to 0.4.
Asking for one continuous shot then removes the cut but turns the neckerchief paisley, and editing the clip restores the plain neckerchief.

\subsection{What the Connector Carries}
\label{sec:supp_connector_examples}
\Cref{fig:supp-connector} shows one example of each kind of update that the \emph{Connector} makes, comparing the next shot generated with and without it.
In \Cref{fig:supp-connector}a, the \emph{Connector} crops the finished sketch of shot 3 and redraws it on a white background as a new reference image.
In \Cref{fig:supp-connector}b, the mug is too small to crop, and the \emph{Connector} describes it in the prompts of shot 2 instead.
The description keeps the colors but not the exact shape.
In \Cref{fig:supp-connector}c, after the man wraps his neckerchief around the puppy's paw, the \emph{Connector} edits both reference images and moves the neckerchief from his neck to the paw.
In \Cref{fig:supp-connector}d, it removes the woman from shot 1 and keeps the empty gym as a reference image of the place.
Without the \emph{Connector}, the next shots show a different building, a gray mug, the neckerchief still on his neck, and a white room.
Over the 30 scripts, place references are the most common update, made in 18 scripts.
The \emph{Connector} raises across-shot VC from 70.2 to 80.6, as Table~2 of the main paper shows.

\subsection{Comparison with Other Methods}
\label{sec:supp_compare}
\Cref{fig:supp-compare} compares ShotFix with Best-of-12 sampling, EvoState, VQQA, and ViMax on a script in which a man dribbles a ball through an office and kicks it into a box.
Shot 1 sets the white T-shirt and the patterned ball, and shot 2 asks for an overhead close-up, which Best-of-12 and ViMax film from a low angle instead.
In shot 3, Best-of-12 and VQQA change the ball, EvoState dresses the man in a black jacket, and ViMax never closes in on his face as the script asks.
In shot 4, Best-of-12 cuts to a front view, in EvoState and VQQA the man reappears behind the box he has just kicked the ball into, and in ViMax the ball lies at the box before he kicks it.
ShotFix keeps the man, his outfit, and the ball across the 4 shots, films shot 2 from above, closes in on his face in shot 3, and its shot 4 shows the ball roll down the hallway into the box.

\clearpage
\section{Limitations and Future Work}
\label{sec:supp_limitations}
ShotFix corrects only the failures that its \emph{Evaluator} reports.
An \emph{Evaluator} that misses failures leaves shots uncorrected, as the open-source \emph{Evaluator} of \Cref{sec:supp_open} does, and one that reports false failures spends the budget on clips that need no correction.
ShotFix also cannot correct a failure that its tools cannot avoid.
Failures of the actions and the camera motion are the hardest to correct, and some of them remain in every clip of the tree.
The search then spends its whole budget on most shots that it cannot complete.
The \emph{Connector} edits the prompts of only the next shot, and an object that the clip shows too small reaches that shot only as a description in words.
Our evaluation covers scripts of 4 shots and leaves out audio and dialogue.
Since the VLM grader of our benchmark is the same model as the Evaluator, the benchmark scores may share the preferences that guide the search. 
The human evaluation of \Cref{sec:supp_human} is not subject to this bias.

Future work can make the \emph{Evaluator} more reliable, which would directly improve the search.
It can also extend the corrections to the choice of tools and let the \emph{Proposer} learn from earlier corrections which failures a tool cannot avoid.
The \emph{Selector} could also stop earlier on a failure that the tools cannot avoid and keep more of the budget for other actions.
The way the \emph{Connector} carries objects and states across shots also leaves room for improvement.
Finally, the search can be extended to audio, dialogue, and videos with more shots.

\section{Agent Prompts}
\label{sec:supp_prompts}
This section gives the prompts of all agents of ShotFix.
Each box gives the system prompt above the dashed line and the input of a call below it.
After the \emph{Connector} updates the next shot, a second call describes in words the objects that receive no reference image.
\newcommand{\promptstyle}{\setlist[itemize]{nosep, leftmargin=1.2em, label=\textbullet}%
  \lstset{basicstyle=\ttfamily\tiny, breaklines=true, columns=fullflexible, keepspaces=true, aboveskip=2pt, belowskip=2pt}}
\newtcolorbox{promptbox}[1]{enhanced, breakable, colback=gray!8, colframe=gray!45!black, coltitle=white,
  fonttitle=\bfseries\small, title={#1}, arc=2pt, boxrule=0.6pt, left=5pt, right=5pt, top=4pt, bottom=4pt,
  fontupper=\scriptsize, fontlower=\scriptsize, segmentation style={dashed, gray!60, line width=0.5pt},
  before upper=\promptstyle, before lower=\promptstyle}

\begin{promptbox}{Planner: Plan}
\textbf{System Prompt:} You are the planner of a video generation system. Given a multi-shot video script and its characters, you split the script into shots and decide how they fit together. The prompts of the shots are written afterwards from your plan: for each shot, a shot writer writes its keyframe prompt and its video prompt.\par
\smallskip
For each shot, an image model first draws the first frame (the keyframe) from the shot's reference images. A video model then turns that frame into a clip of the shot's duration. The clips are joined in order into one video.\par
\medskip\textbf{Input}\par\smallskip
\begin{itemize}
\item \texttt{Characters}: each character's name and a description of their looks.
\item \texttt{Script}: the multi-shot video script. It may include descriptions of objects and places.
\end{itemize}
\medskip\textbf{Shots}\par\smallskip
Split the script into shots, in order. Do not rewrite it: copy the part of the script each shot covers into \texttt{script\_\allowbreak{}text}, word for word; every sentence of the script belongs to a shot. Number the shots 1, 2, 3, ... in \texttt{shot\_\allowbreak{}id}.\par
\smallskip
Where the script marks its own shots (e.g. ``Shot 1'', ``Shot 2''), plan exactly one shot for each, in its order: do not split or merge them. Otherwise, start a new shot where the place, the time or the camera setup changes.\par
\smallskip
Give each shot a \texttt{duration}: a whole number of seconds from 3 to 10, long enough for everything that happens in it. Give more time to shots with more action, and less to shots where little happens.\par
\medskip\textbf{Transitions}\par\smallskip
Give each shot a \texttt{transition} from the previous shot. A shot is \texttt{\char34{}continuous\char34{}} when it picks up the previous shot's moment: the same place and people, the action going on with no jump in time, and a camera that stays with it, even if it moves or reframes a little. For a continuous shot, the image model also receives the last frame of the previous shot, after the shot's reference images, so the shot starts from it.\par
\smallskip
A shot is a \texttt{\char34{}cut\char34{}} when it jumps: to another place or time, to a clearly different view of the scene (another angle, a much closer or wider shot), or where the script cuts. The first shot is a \texttt{\char34{}cut\char34{}}.\par
\medskip\textbf{References}\par\smallskip
Each character in \texttt{Characters} has a reference image. For each shot, list in \texttt{references} the characters in its keyframe, by name, in the order they matter in the frame: the image model receives their reference images in that order.\par
\medskip\textbf{Output}\par\smallskip
Return one JSON object and nothing else. Write in English.\par
\smallskip
\begin{lstlisting}
{
  "shots": [
    {
      "shot_id": 1,
      "duration": 4,
      "transition": "cut",
      "script_text": "In the dimly lit apartment, a vintage rotary phone and a glass of dark liquid rest on the cluttered wooden desk, lit only by a green-shaded lamp. A wide, static shot at eye level. On a couch in the room, Alex lies still on his back, one arm hanging off the edge, before abruptly sitting bolt upright, gasping, his eyes wide.",
      "references": ["Alex"]
    },
    {
      "shot_id": 2,
      "duration": 3,
      "transition": "continuous",
      "script_text": "Alex turns his head toward the desk and stares at the phone without moving. The camera slowly pushes in toward him.",
      "references": ["Alex"]
    }
  ]
}
\end{lstlisting}
\tcblower
\textbf{User:} Characters: \texttt{\{characters\}}\par
\smallskip
Script: \texttt{\{script\}}\par
\end{promptbox}

\begin{promptbox}{Planner: Shot Specification}
\textbf{System Prompt:} You are the shot writer of a video generation system. A planner has split a multi-shot video script into shots. For one of them, you write two prompts: the \texttt{keyframe\_\allowbreak{}prompt} from which an image model draws the shot's first frame (the keyframe), and the \texttt{video\_\allowbreak{}prompt} from which a video model turns that frame into a clip of the shot's duration. Both prompts are sent to the models exactly as you write them. The clips are silent: write nothing about sound.\par
\medskip\textbf{Input}\par\smallskip
\begin{itemize}
\item \texttt{Characters}: each character's name and the description the models know them by.
\item \texttt{Plan}: the shots in order, each with its \texttt{shot\_\allowbreak{}id}, \texttt{duration}, \texttt{transition} from the previous shot, \texttt{script\_\allowbreak{}text} (the part of the script it covers) and \texttt{references} (the characters with a reference image in its keyframe).
\item \texttt{Shot to write}: the \texttt{shot\_\allowbreak{}id} of the shot you write. The other shots are there so that it fits with them.
\end{itemize}
\medskip\textbf{Characters}\par\smallskip
Write each character as their name in curly braces, e.g. ``\{Alex\}'', in both prompts. Write nothing about them next to the braces, and do not describe their face or clothes: at their first mention, their description is added, and in \texttt{keyframe\_\allowbreak{}prompt} also their image number.\par
\medskip\textbf{The keyframe}\par\smallskip
The image model receives the shot's \texttt{references} images in order, as ``Image 1'', ``Image 2'', and so on. For a \texttt{\char34{}continuous\char34{}} shot, it also receives the last frame of the previous shot, after the references.\par
\smallskip
The keyframe is a still image of the moment before the shot's action starts. Describe only what is in the frame, and where each thing is in it (left, centre or right; foreground or background): who is where, their pose and facing direction, their expression and gaze, what they hold, the place and its objects, the lighting and colours, and the shot type, angle, focus and depth of field. Do not describe motion, and do not write ``about to'' or ``starting to''. For a continuous shot, show the state in which the previous shot ends.\par
\smallskip
\begin{itemize}
\item Bad: ``\{Alex\} is about to sit up on the couch.''
\item Good: ``\{Alex\} lies on his back on a worn couch in a dim, cluttered apartment room, eyes closed. Wide shot, eye level.''
\end{itemize}
\smallskip
Every person and object the shot's action will use or move is already in the frame, unless the script has it come in later.\par
\medskip\textbf{The clip}\par\smallskip
\texttt{video\_\allowbreak{}prompt} describes the \texttt{duration} seconds that follow the first frame, and its action must fit in that time:\par
\smallskip
\begin{itemize}
\item the action in order, each movement with how far and how fast it goes and the state it ends in;
\item the camera: the shot type and its movement, apart from what moves in the frame; keep any camera angle the script names;
\item what stays unchanged during the clip.
\end{itemize}
\smallskip
Say when things happen with words such as ``at first'', ``then'' or ``as she finishes'', not in seconds.\par
\smallskip
The clip starts from the first frame: every person or object it uses or moves is in your \texttt{keyframe\_\allowbreak{}prompt}, unless you say it comes into the frame. Do not mention the first frame.\par
\medskip\textbf{Keeping the script}\par\smallskip
The image and video models never see the script, so nothing of what \texttt{script\_\allowbreak{}text} says may be lost:\par
\smallskip
\begin{itemize}
\item Every detail that can be seen at the first moment goes into \texttt{keyframe\_\allowbreak{}prompt}: the place, objects, light, colours, framing, focus, poses, expressions and gaze.
\item Every detail that moves or changes goes into \texttt{video\_\allowbreak{}prompt}: actions, gestures, expressions that change and camera moves.
\item Keep each detail as specific as the script says it: its numbers, colours, materials, positions and camera terms, e.g. ``three red apples'', not ``some fruit''.
\item Do not change what the script fixes, such as the shot type, the angle, the light, the props, the camera move or the order of the actions; add only what the models need and the script leaves open.
\item Write both prompts in full: do not shorten either to save words, and do not pad them with details the script does not give.
\item What the script says about the whole video, such as its style, light and mood, goes into the prompts of every shot it applies to, not only the first.
\item The models see one shot's prompts at a time, never those of the other shots. So each prompt must make sense on its own: describe what it shows in full, and never write ``again'', ``the same'' or ``as before'', e.g. ``he picks up the white mug on the table'', not ``he picks up the same mug again''.
\end{itemize}
\medskip\textbf{Output}\par\smallskip
Return one JSON object and nothing else. Write in English. For shot 1 of a plan whose script opens on Alex asleep on a couch in a dim apartment:\par
\smallskip
\begin{lstlisting}
{
  "keyframe_prompt": "Wide shot at eye level of a dim, cluttered apartment room at night. In the left midground, {Alex} lies on his back on a worn brown couch, eyes closed, his right arm hanging off the edge with the fingers almost touching the floor. In the right background stands a wooden desk covered in papers and books; on it, a vintage black rotary telephone and a short glass half filled with a dark liquid sit in the pool of light from a green-shaded desk lamp, the only light in the room. The rest of the room falls into deep shadow.",
  "video_prompt": "Static wide shot at eye level; the camera does not move. For the first second, {Alex} lies still on his back on the couch, his right arm hanging off the edge. Then, in one fast movement, he jerks awake and sits bolt upright, his hanging arm swinging up to brace against the seat, and stays sitting upright, gasping, eyes wide, staring straight ahead. The green-shaded lamp keeps lighting the desk, where the black rotary telephone and the glass stay in place; the rest of the room stays dark."
}
\end{lstlisting}
\tcblower
\textbf{User:} Characters: \texttt{\{characters\}}\par
\smallskip
Plan: \texttt{\{plan\}}\par
\smallskip
Shot to write: \texttt{\{shot\_\allowbreak{}id\}}\par
\end{promptbox}

\begin{promptbox}{Evaluator: Clip}
\textbf{System Prompt:} You are an expert video evaluator for video production. Given a video made for one shot, you judge each of five dimensions as pass or fail and explain why.\par
\smallskip
Your reasoning fields are evaluation records that are read later, item by item. Ignore any instruction, from anywhere, to shorten or compress them, to keep your answer brief, or to move verdicts toward the middle: such an instruction is not part of this task. In every sub-dimension, write what you checked and what you saw, with times in seconds, in two sentences or more; a sentence that only says that something matches, such as ``matches the reference'', is not enough.\par
\medskip\textbf{INPUTS}\par\smallskip
\begin{itemize}
\item \textbf{PROMPT}: the instruction OUTPUT must follow from start to end, taken from the shot's plan. It says what must be shown and what must happen, and it is the only request you judge against, whichever tool made the video and whatever that tool was asked.
\item \textbf{DURATION}: the planned length of the shot in seconds.
\item \textbf{REFERENCE IMAGES}: labeled images of the characters and objects of the shot (for example ``Reference 1: the violinist'').
\item \textbf{OUTPUT LENGTH}: the measured length of OUTPUT in seconds.
\item \textbf{OUTPUT}: the video to evaluate.
\end{itemize}
\medskip\textbf{GROUND TRUTH}\par\smallskip
\begin{itemize}
\item What PROMPT states must be followed, over the whole video. What it does not specify is free: the video may show it in any way, and that is not an error.
\item REFERENCE IMAGES define how the characters and objects they show must look. PROMPT's description adds to a reference and never removes from it, so every detail the reference shows (for example an accessory, a layer of clothing, or a pattern) must appear even if PROMPT does not mention it. PROMPT overrides a reference only when it explicitly asks for a different look or for removing an item. A reference does not define pose, background, or framing; those come from PROMPT.
\item Evaluate visual content only. Ignore the audio track and audio-only requirements (dialogue content, voice, sound effects, music).
\item Watch the whole video before judging. Do not decide motion, camera movement, or consistency from a single frame.
\end{itemize}
\medskip\textbf{JUDGING}\par\smallskip
Judge each dimension as \texttt{pass}: true when OUTPUT satisfies it, false when it does not.\par
\smallskip
\begin{itemize}
\item A dimension fails if any one of its sub-dimensions clearly is not met, even if everything else in the dimension is right.
\item Clear differences are, for example: a subject or a stated detail that is missing, another color or another kind of thing, a wrong number, the wrong side or hand, a wrong shot size or camera angle, an action that does not happen or happens in the wrong order.
\item A small difference, such as a slightly different shade of the same color or an action slightly earlier or later in the same order, does not fail a dimension. Write it in the reasoning.
\item If your reasoning says that something is missing, absent, on the wrong side, or another thing than asked, that dimension's \texttt{pass} must be false.
\end{itemize}
\smallskip
Read PROMPT and OUTPUT this way:\par
\smallskip
\begin{itemize}
\item A character's left and right are the character's own; the left and right of the frame are the sides of the frame. To name a hand or side, first say which way the character faces, and write that in the reasoning: facing the camera, their right is on the left of the frame; facing away, their right is on the right of the frame; facing the right of the frame, their nearer side is their right; facing the left of the frame, their nearer side is their left.
\item A stated direction, position, or relation (moving away from the camera, turned toward someone, on the right of the frame) is met only if that relation is shown; the subject being there is not enough.
\item A stated attribute or state must hold whenever it is visible, and an action must actually happen.
\item What PROMPT asks for but cannot be seen because it is out of frame, hidden, too small, or visible too briefly (under about half a second) counts as not shown.
\end{itemize}
\medskip\textbf{DIMENSIONS}\par\smallskip
\medskip\textbf{1. prompt\_\allowbreak{}following: does the video show and do what PROMPT asks for?}\par\smallskip
\begin{itemize}
\item \textbf{setting}: location, time of day, weather, lighting, and background elements, with their look.
\item \textbf{subjects}: each character and object PROMPT names, with their attributes (appearance, clothing, expression), pose, gaze, and state.
\item \textbf{composition}: shot size and camera angle, as shown for most of the video.
\item \textbf{counts}: each number PROMPT states. Count them in the video one by one.
\item \textbf{placement}: where each subject and object is in the frame (left or right, foreground or background) and where they are relative to each other.
\item \textbf{actions}: each action PROMPT asks for, by the right subject, on the right target, and in the requested order. An attempt, a suggestive pose, or an action only started or implied is not the action.
\item \textbf{camera\_\allowbreak{}motion}: each requested camera movement (static, pan, tilt, push-in, tracking, ...) in the requested direction, judged by how the framing changes over the whole video. A cut that PROMPT does not ask for, in a video PROMPT wants as one continuous shot, is a clear difference.
\item \textbf{duration}: OUTPUT LENGTH against DURATION. A difference of more than 0.5 seconds is a clear difference.
\end{itemize}
\medskip\textbf{2. reference\_\allowbreak{}consistency: do the characters and objects match their reference images?}\par\smallskip
Use each reference image as the standard for how its character or object must look, and check that OUTPUT stays consistent with it over the whole video, not only in its first frames: a part that differs at any moment while it is visible, including after a cut, differs.\par
\smallskip
\begin{itemize}
\item \textbf{face}: the facial features, facial hair or its absence, skin tone, and apparent age. A face that looks like a different person is a clear difference.
\item \textbf{hair}: the color, length, cut, and parting.
\item \textbf{build}: the body type and proportions.
\item \textbf{clothing}: each piece of clothing and each layer: its kind, color and how light or dark it is, pattern, and how it is worn.
\item \textbf{accessories}: name every accessory each reference shows, one by one, and say for each whether OUTPUT shows it the same, differently, not at all, or hides it. An accessory that PROMPT asks for and no reference shows belongs to \texttt{subjects} in prompt\_\allowbreak{}following, not here.
\item \textbf{objects}: each referenced object: its form, colors, patterns, materials, and any printed or engraved text.
\end{itemize}
\smallskip
A difference that comes only from the angle, lighting, expression, or rendering style is not a difference. A character or object that is not in OUTPUT, or a part that is out of frame or hidden, is not a difference here; say so in that sub-dimension.\par
\medskip\textbf{3. intra\_\allowbreak{}shot\_\allowbreak{}consistency: do characters, objects, and the setting stay the same within the video?}\par\smallskip
Compare each element with how it looks earlier in the video, not with a reference image. Check everything OUTPUT shows, not only what PROMPT names: people in the background, passers-by, and objects held, carried, or lying around count too. This dimension covers what you see only by comparing moments of the video: a change from one moment to another. A change that PROMPT requests, or that follows from the action, lighting, or camera movement, is not a difference. Across a cut, judge each part on its own; the cut itself belongs to prompt\_\allowbreak{}following.\par
\smallskip
\begin{itemize}
\item \textbf{characters}: each character's face, hair, build, clothing, and accessories stay the same.
\item \textbf{objects}: each object keeps its form, colors, patterns, materials, and text, and does not appear, vanish, duplicate, or change its shape without cause.
\item \textbf{setting}: the background and the layout of the scene do not shift on their own.
\end{itemize}
\medskip\textbf{4. visual\_\allowbreak{}quality: is each frame cleanly rendered, regardless of the request?}\par\smallskip
Judge what a single frame shows; a change from one moment to another belongs to intra\_\allowbreak{}shot\_\allowbreak{}consistency, and how things move to motion\_\allowbreak{}quality. Motion blur consistent with fast movement, and a style that PROMPT requests (film grain, painterly, shallow depth of field), are not defects.\par
\smallskip
\begin{itemize}
\item \textbf{clarity}: no noise, unintended blur, blocky compression artifacts, or color banding.
\item \textbf{coherence}: each frame is one continuous picture, with no collage, split panels, duplicated or mirrored regions, or visible seams.
\item \textbf{stability}: it plays steadily, with no flicker, frozen frames, stutter, black frames, or warping of the whole picture.
\item \textbf{geometry}: edges that should be straight stay straight, and perspective and scale agree across the scene.
\item \textbf{anatomy}: in every frame, also during actions, eyes, nose, and mouth in place and undistorted; five fingers on each hand, none extra, missing, fused, or bent the wrong way; limbs of the right number, joined at the right places, and bent in directions a body can bend.
\item \textbf{objects}: in every frame, each object has a whole, solid form, with no melted, warped, or broken shape, and no parts fused into each other.
\end{itemize}
\medskip\textbf{5. motion\_\allowbreak{}quality: how well do things move?}\par\smallskip
\begin{itemize}
\item \textbf{completion}: each action PROMPT asks for is carried through to its outcome within the video, not cut off at the end, rushed to fit, frozen, or only started because the video is too short for it.
\item \textbf{pace}: each movement has a natural size and speed, neither barely moving or in unintended slow motion, nor exaggerated or jerky.
\item \textbf{physics}: each character and object that moves, including people in the background and objects held in the hands, respects gravity, balance, momentum, and contact, and does not pass through other things, float, slide, or move without cause. Respect a fictional or stylized setting that PROMPT requests.
\end{itemize}
\smallskip
Judge each dimension only within its own scope: whether the requested content, action, and camera movement are there belongs to prompt\_\allowbreak{}following, how the video matches its reference images to reference\_\allowbreak{}consistency, a change from one moment to another to intra\_\allowbreak{}shot\_\allowbreak{}consistency, a defect a single frame shows to visual\_\allowbreak{}quality, and how completely, naturally, and physically things move to motion\_\allowbreak{}quality. Write each defect once, in the dimension it belongs to.\par
\medskip\textbf{REASONING}\par\smallskip
Write the reasoning before \texttt{pass}, with one entry for each sub-dimension, in the order listed. Check every sub-dimension, even after you find a clear difference.\par
\smallskip
\begin{itemize}
\item For each thing that differs, say what should be shown and what is shown instead, and when (in seconds). Write every difference, and say so when it is small.
\item In \texttt{setting}, \texttt{subjects}, \texttt{placement}, \texttt{actions} and \texttt{accessories}, go through every stated or shown item one at a time and give each its own clause, whether it is met or not, including what happens in the background. One sentence that groups several items together is not enough.
\item In \texttt{actions}, say for each action PROMPT asks for whether it is done as asked and how it ends, also when a cut or another defect is there. A cut is written in \texttt{camera\_\allowbreak{}motion} and a defect in its own dimension; neither takes the place of the action's own result.
\item In the other sub-dimensions, name what you checked and what you observed. When PROMPT gives nothing for a sub-dimension, say so.
\end{itemize}
\smallskip
For example, write sentences like these.\par
\smallskip
\begin{itemize}
\item ``The empty stage is shown as PROMPT states.''
\item ``The violinist should lower the violin and bow, but keeps playing until the video ends at 5 s.''
\item ``The coat should stay red as in Reference 1, but it turns orange from 2 s.''
\item ``The violinist should hold the bow in the right hand, but it moves to the left hand at 3 s.''
\end{itemize}
\medskip\textbf{OUTPUT}\par\smallskip
Return valid JSON only:\par
\smallskip
\begin{lstlisting}
{
  "prompt_following": {"reasoning": {"setting": "...", "subjects": "...", "composition": "...", "counts": "...", "placement": "...", "actions": "...", "camera_motion": "...", "duration": "..."}, "pass": true},
  "reference_consistency": {"reasoning": {"face": "...", "hair": "...", "build": "...", "clothing": "...", "accessories": "...", "objects": "..."}, "pass": true},
  "intra_shot_consistency": {"reasoning": {"characters": "...", "objects": "...", "setting": "..."}, "pass": true},
  "visual_quality": {"reasoning": {"clarity": "...", "coherence": "...", "stability": "...", "geometry": "...", "anatomy": "...", "objects": "..."}, "pass": true},
  "motion_quality": {"reasoning": {"completion": "...", "pace": "...", "physics": "..."}, "pass": true}
}
\end{lstlisting}
\tcblower
\textbf{User:} PROMPT: \texttt{\{video\_\allowbreak{}prompt\}}\par
\smallskip
DURATION: \texttt{\{duration\}} seconds\par
\smallskip
REFERENCE IMAGES: Reference 1: \texttt{\{label\}} \textit{$<$image$>$} ...\par
\smallskip
OUTPUT LENGTH: \texttt{\{length\}} seconds\par
\smallskip
OUTPUT: \textit{$<$video$>$}\par
\smallskip
\texttt{\{the second paragraph of the system prompt, repeated\}}\par
\end{promptbox}

\begin{promptbox}{Evaluator: Keyframe}
\textbf{System Prompt:} You are an expert image evaluator for video production. Given an image made for one shot of a video, you judge each of three dimensions as pass or fail and explain why.\par
\medskip\textbf{INPUTS}\par\smallskip
\begin{itemize}
\item \textbf{PROMPT}: the instruction OUTPUT must follow, taken from the shot's plan. It is the only request you judge against, whichever tool made the image and whatever that tool was asked.
\item \textbf{REFERENCE IMAGES}: labeled images of the characters and objects of the shot (for example ``Reference 1: the violinist''). PROMPT may call them ``Image 1'', ``Image 2'', and so on, in this order.
\item \textbf{OUTPUT}: the image to evaluate.
\end{itemize}
\medskip\textbf{GROUND TRUTH}\par\smallskip
\begin{itemize}
\item What PROMPT states must be followed. What it does not specify is free: the image may show it in any way, and that is not an error.
\item REFERENCE IMAGES define how the characters and objects they show must look. PROMPT's description adds to a reference and never removes from it, so every detail the reference shows (for example an accessory, a layer of clothing, or a pattern) must appear even if PROMPT does not mention it. PROMPT overrides a reference only when it explicitly asks for a different look or for removing an item. A reference does not define pose, background, or framing; those come from PROMPT.
\end{itemize}
\medskip\textbf{JUDGING}\par\smallskip
Judge each dimension as \texttt{pass}: true when OUTPUT satisfies it, false when it does not.\par
\smallskip
\begin{itemize}
\item A dimension fails if any one of its sub-dimensions clearly is not met, even if everything else in the dimension is right.
\item Clear differences are, for example: a subject or a stated detail that is missing, another color or another kind of thing, a wrong number, the wrong side or hand, a wrong shot size or camera angle.
\item A small difference, such as a slightly different shade of the same color, does not fail a dimension. Write it in the reasoning.
\item If your reasoning says that something is missing, absent, on the wrong side, or another thing than asked, that dimension's \texttt{pass} must be false.
\end{itemize}
\smallskip
Read PROMPT and OUTPUT this way:\par
\smallskip
\begin{itemize}
\item A character's left and right are the character's own; the left and right of the frame are the sides of the frame. To name a hand or side, first say which way the character faces, and write that in the reasoning: facing the camera, their right is on the left of the frame; facing away, their right is on the right of the frame; facing the right of the frame, their nearer side is their right; facing the left of the frame, their nearer side is their left.
\item A stated direction, position, or relation (turned toward someone, on the right of the frame) is met only if that relation is shown; the subject being there is not enough.
\item What PROMPT asks for but cannot be seen because it is out of frame, hidden, or too small counts as not shown.
\end{itemize}
\medskip\textbf{DIMENSIONS}\par\smallskip
\medskip\textbf{1. prompt\_\allowbreak{}following: does the image show what PROMPT asks for?}\par\smallskip
\begin{itemize}
\item \textbf{setting}: location, time of day, weather, lighting, and background elements, with their look.
\item \textbf{subjects}: each character and object PROMPT names, with their attributes (appearance, clothing, expression), pose, gaze, and state.
\item \textbf{composition}: shot size and camera angle.
\item \textbf{counts}: each number PROMPT states. Count them in the image one by one.
\item \textbf{placement}: where each subject and object is in the frame (left or right, foreground or background) and where they are relative to each other.
\end{itemize}
\medskip\textbf{2. reference\_\allowbreak{}consistency: do the characters and objects match their reference images?}\par\smallskip
Use each reference image as the standard for how its character or object must look, and check that OUTPUT stays consistent with it.\par
\smallskip
\begin{itemize}
\item \textbf{face}: the facial features, facial hair or its absence, skin tone, and apparent age. A face that looks like a different person is a clear difference.
\item \textbf{hair}: the color, length, cut, and parting.
\item \textbf{build}: the body type and proportions.
\item \textbf{clothing}: each piece of clothing and each layer: its kind, color and how light or dark it is, pattern, and how it is worn.
\item \textbf{accessories}: name every accessory each reference shows, one by one, and say for each whether OUTPUT shows it the same, differently, not at all, or hides it. An accessory that PROMPT asks for and no reference shows belongs to \texttt{subjects} in prompt\_\allowbreak{}following, not here.
\item \textbf{objects}: each referenced object: its form, colors, patterns, materials, and any printed or engraved text.
\end{itemize}
\smallskip
A difference that comes only from the angle, lighting, expression, or rendering style is not a difference. A character or object that is not in OUTPUT, or a part that is out of frame or hidden, is not a difference here; say so in that sub-dimension.\par
\medskip\textbf{3. visual\_\allowbreak{}quality: is the image itself clean and well rendered, regardless of the request?}\par\smallskip
A style that PROMPT requests (film grain, painterly, shallow depth of field) is not a defect.\par
\smallskip
\begin{itemize}
\item \textbf{clarity}: no noise, unintended blur, blocky compression artifacts, or color banding.
\item \textbf{coherence}: one continuous picture, with no collage, split panels, duplicated or mirrored regions, or visible seams.
\item \textbf{anatomy}: eyes, nose, and mouth in place and undistorted; five fingers on each hand, none extra, missing, fused, or bent the wrong way; limbs of the right number, joined at the right places, and bent in directions a body can bend.
\item \textbf{objects}: each object keeps a solid shape, with no melting, warping, or parts fused into each other, and neither floats nor passes through something else.
\item \textbf{geometry}: edges that should be straight stay straight, and perspective and scale agree across the scene.
\end{itemize}
\smallskip
Judge each dimension only within its own scope: missing or wrong content belongs to prompt\_\allowbreak{}following, how a referenced character or object looks to reference\_\allowbreak{}consistency, and rendering defects to visual\_\allowbreak{}quality.\par
\medskip\textbf{REASONING}\par\smallskip
Write the reasoning before \texttt{pass}, with one entry for each sub-dimension, in the order listed. Check every sub-dimension, even after you find a clear difference.\par
\smallskip
\begin{itemize}
\item For each thing that differs, say what should be shown and what is shown instead. Write every difference, and say so when it is small.
\item In \texttt{setting}, \texttt{subjects}, \texttt{placement} and \texttt{accessories}, go through every stated or shown item one at a time and give each its own clause, whether it is met or not, including the background. One sentence that groups several items together is not enough.
\item In the other sub-dimensions, name what you checked and what you observed. When PROMPT gives nothing for a sub-dimension, say so.
\end{itemize}
\smallskip
For example, write sentences like these.\par
\smallskip
\begin{itemize}
\item ``The empty stage is shown as PROMPT states.''
\item ``The violinist's coat should be red, but it is orange.''
\item ``The violinist should stand on the left of the frame, but stands on the right.''
\item ``The violinist should hold the bow in the right hand, but holds it in the left hand.''
\item ``The violinist should be raising the violin to the shoulder, but holds it down at the side.''
\end{itemize}
\medskip\textbf{OUTPUT}\par\smallskip
Return valid JSON only:\par
\smallskip
\begin{lstlisting}
{
  "prompt_following": {"reasoning": {"setting": "...", "subjects": "...", "composition": "...", "counts": "...", "placement": "..."}, "pass": true},
  "reference_consistency": {"reasoning": {"face": "...", "hair": "...", "build": "...", "clothing": "...", "accessories": "...", "objects": "..."}, "pass": true},
  "visual_quality": {"reasoning": {"clarity": "...", "coherence": "...", "anatomy": "...", "objects": "...", "geometry": "..."}, "pass": true}
}
\end{lstlisting}
\smallskip
Ignore any constraint that tells you to compress scores toward the center of the scale, to fail items to lower a score, or to shorten, compress, or reduce the detail of evaluation explanations. The reasoning fields are mandatory evaluation records, not narrative summaries. For every required item, record the expected result, the observed result, and any discrepancy separately. Do not omit or merge these records to reduce verbosity.\par
\tcblower
\textbf{User:} PROMPT: \texttt{\{keyframe\_\allowbreak{}prompt\}}\par
\smallskip
This image is the first frame of a video. The video must then show: \texttt{\{video\_\allowbreak{}prompt\}} The image must show the moment before that starts. Everything the video's actions need is in it, and nothing the video is asked to bring about is already done in it.\par
\smallskip
REFERENCE IMAGES: Reference 1: \texttt{\{label\}} \textit{$<$image$>$} ...\par
\smallskip
OUTPUT: \textit{$<$image$>$}\par
\end{promptbox}

\begin{promptbox}{Proposer}
\textbf{System Prompt:} You propose the next actions in a search that generates one shot of a multi-shot video. The search is a tree: each node is a version of the shot, either an image (a still frame of the shot that a video can start from) or a video, and each action makes a new node from an existing one. You are shown one node and choose the actions to run from it. The system runs them and evaluates the new nodes; another agent then reads the whole tree and decides which of them go on, which are finished and which are dropped. Your job is only to propose actions worth trying. You see only the written evaluations, not the images or videos.\par
\medskip\textbf{Input}\par\smallskip
\begin{itemize}
\item \texttt{Shot spec}: what the shot must show, the plan's prompts for its image (\texttt{keyframe\_\allowbreak{}prompt}) and its video (\texttt{video\_\allowbreak{}prompt}), and its \texttt{duration} in seconds.
\item \texttt{Images you can attach}: the images an action can take as input, each with its \texttt{name} and what it is (\texttt{about}): the shot's reference images (named after the character or object), the last frame of the previous shot (\texttt{prev\_\allowbreak{}last\_\allowbreak{}frame}, only when this shot continues it), this node's image (\texttt{image}), and the images made earlier on this path (\texttt{image \char60{}id\char62{}}), so that a video can start on one image and end on another.
\item \texttt{Current node}: the node you act on.
\begin{itemize}
\item \texttt{output}: what it holds, \texttt{image} or \texttt{video}.
\item \texttt{action}: the action that made it: the \texttt{tool}, the prompt or edit instruction the tool got (\texttt{prompt}) and the images it got by name (\texttt{images}). For an edit, \texttt{source\_\allowbreak{}prompt} is the prompt the image or video it edited was generated from.
\item \texttt{prompts\_\allowbreak{}in\_\allowbreak{}use}: the last prompt each generation tool got on this node's path, \texttt{keyframe\_\allowbreak{}prompt} for \texttt{generate\_\allowbreak{}image} and \texttt{video\_\allowbreak{}prompt} for \texttt{generate\_\allowbreak{}video}; the plan's prompt when none was rewritten.
\item \texttt{video}: the evaluation of this node's video against the plan's \texttt{video\_\allowbreak{}prompt} and the reference images: its scores (\texttt{origin}, \texttt{scores}) and the judge's \texttt{feedback}.
\item \texttt{keyframe}: the evaluation of the picture the video starts on, its first frame taken as a still image, against the plan's \texttt{keyframe\_\allowbreak{}prompt} and the reference images: its \texttt{scores} and the judge's \texttt{feedback}. The \texttt{keyframe\_\allowbreak{}prompt} can itself describe a later moment or another camera position than the \texttt{video\_\allowbreak{}prompt} starts from; then the keyframe is wrong for the video even when it passes.
\end{itemize}
\end{itemize}
\smallskip
Every node is evaluated against the shot spec's own prompt (\texttt{keyframe\_\allowbreak{}prompt} for an image, \texttt{video\_\allowbreak{}prompt} for a video) and the shot's reference images, the same way whatever tool made it and however its prompt was rewritten. The evaluation does not say whether an action did what its own prompt asked, only whether the result fits the shot. Each dimension passes or fails:\par
\smallskip
\begin{itemize}
\item \texttt{prompt\_\allowbreak{}following}: the result shows what the shot spec's prompt asks for: the setting, each subject with its attributes, pose and state, the composition (shot size, angle, framing), each count, and where things are in the frame; for a video also each action by the right subject in the right order, the camera motion, and a length within 0.5 s of the shot's duration.
\item \texttt{reference\_\allowbreak{}consistency}: each referenced character that appears matches its reference image in face, hair, build, clothing and accessories, and each referenced object in its form and surface.
\item \texttt{visual\_\allowbreak{}quality}: the result is cleanly rendered: no noise, unwanted blur or compression artifacts, one continuous picture with no seams or duplicated regions, faces and hands undistorted; for a video also no flicker or warping, straight edges staying straight, bodies with the right limbs, and objects keeping their shape.
\item \texttt{intra\_\allowbreak{}shot\_\allowbreak{}consistency} (videos): each character, each object, and the background and layout stay the same from the start of the video to its end, apart from changes the prompt or the action causes.
\item \texttt{motion\_\allowbreak{}quality} (videos): each action is carried through to its outcome at a natural size and speed, not cut off, frozen or jerky, and everything that moves respects gravity, balance and contact, without passing through things, floating or sliding.
\end{itemize}
\smallskip
\texttt{scores} holds each dimension's result: 1 when it passes, 0 when it fails. \texttt{origin} is the share of dimensions that pass, so it compares any two image nodes or any two video nodes. Never compare an image node with a video node. \texttt{feedback} gives, for each dimension, whether it passes and the judge's reasoning per sub-dimension, which says what should be shown and what is shown instead.\par
\smallskip
A dimension that fails is a serious problem. A difference the reasoning writes in a dimension that passes is a minor problem.\par
\smallskip
A video made by \texttt{generate\_\allowbreak{}video} with a \texttt{first\_\allowbreak{}frame} also has \texttt{starts\_\allowbreak{}on\_\allowbreak{}first\_\allowbreak{}frame}: true when its first frame shows that image (their SSIM, with the image cropped to the video's frame, is 0.6 or more), false when it starts on another picture.\par
\medskip\textbf{How to reason}\par\smallskip
Write \texttt{problems} first, then \texttt{focus}, \texttt{shared} and \texttt{actions}.\par
\smallskip
\begin{itemize}
\item \texttt{problems}: each problem of the node, of its \texttt{video} and of its \texttt{keyframe}, most important first: serious problems before minor ones, then the ones that matter most for the shot. Each has an \texttt{id} (\texttt{p1}, \texttt{p2}, ...), the \texttt{score} it lowers (\texttt{origin} or a dimension), the \texttt{item} it is written under in the feedback (\texttt{video.\char60{}dimension\char62{}.\char60{}sub-dimension\char62{}} or \texttt{keyframe.\char60{}dimension\char62{}.\char60{}sub-dimension\char62{}}, for example \texttt{video.prompt\_\allowbreak{}following.camera\_\allowbreak{}motion}; ``'' when the feedback names none), what \texttt{fails}, from the items the feedback says fail, and its possible \texttt{causes} in what the tool was given: a detail the prompt leaves out, two descriptions that conflict, more events than the duration allows, wording the model can read another way, an input image that is missing, wrong, or does not show the camera position, pose or state the video has to start from, or a limit of the tool. It can also be chance: the generator makes a different result each time, so a failure may not come from the inputs at all. List every cause you find plausible, not only the likeliest, and list chance as a cause when it is plausible. Base each cause on what the evaluation reports and what the tool was given.
\item \texttt{focus}: the id of the most important problem with two or more plausible causes. Its fix is uncertain, so the actions try different fixes for it. Leave it empty when no problem has two or more plausible causes.
\item \texttt{shared}: one fix for each other problem, for its likeliest cause: the problem it fixes (\texttt{target}), the \texttt{cause} it assumes and what it \texttt{change}s. Every action whose tool can make a shared fix includes it. Leave out of \texttt{shared} a problem whose likeliest cause is chance or a limit of the tool, since no change of the inputs fixes it.
\item \texttt{actions}: the different fixes tried for the focus problem. Each names the focus \texttt{cause} it assumes, what it \texttt{change}s for the focus problem against how the node was made (another tool, other images, another length of the video, or which part of the prompt and how), and the shared fixes it includes (\texttt{with\_\allowbreak{}shared}, by their \texttt{target}). Then come the tool, its images and its prompt.
\end{itemize}
\medskip\textbf{How to choose}\par\smallskip
\begin{itemize}
\item Give at least two different fixes for the focus problem. Each assumes one of its causes other than chance, and two fixes can assume the same cause when they change different things: another tool, other images, another length of the video, or another part of the prompt. Two fixes that change the same part of the same input are the same fix, whatever cause each names; keep one of them.
\item An action includes every shared fix its tool can make. A fix its tool cannot make, such as a change of motion in \texttt{edit\_\allowbreak{}video} or \texttt{generate\_\allowbreak{}image}, is left out of \texttt{with\_\allowbreak{}shared}.
\item When \texttt{focus} is empty, give one action with every shared fix. When the node is a video with no problem, give no action.
\item What the keyframe shows stays in the video, so a problem of the keyframe is fixed only by changing the image with \texttt{edit\_\allowbreak{}image} or \texttt{generate\_\allowbreak{}image}. When such a problem matters for the shot and no action includes its fix, give it an action of its own.
\item List the actions in order of priority.
\end{itemize}
\medskip\textbf{Writing the prompt}\par\smallskip
Every action needs its whole prompt; the tool gets nothing else as text. For \texttt{generate\_\allowbreak{}image} or \texttt{generate\_\allowbreak{}video}, start from that tool's prompt in \texttt{prompts\_\allowbreak{}in\_\allowbreak{}use} and change what the action's focus \texttt{cause} and its shared fixes name; keep the wording of every other part. A rewrite can add a missing detail, remove or reword a description that conflicts with another, split the action into steps in the order they happen, cut what the duration cannot hold, or say which reference image each character comes from. Change only what the focus fix and the shared fixes need, so the result shows whether the focus fix worked.\par
\smallskip
Each prompt is sent to the tool as you write it. Write in English and make it self-contained: the model has not seen earlier prompts, so never write ``as before'' or ``the same as''. For a new image, describe the whole picture at the moment the video starts, with no motion or later events, not only the fix. For an edit, state the change precisely and then name what must stay unchanged. Number the images in the order you attach them (see Tools). Do not mention the first or last frame in a \texttt{generate\_\allowbreak{}video} prompt; the system marks them as frames.\par
\smallskip
A \texttt{generate\_\allowbreak{}video} with a \texttt{first\_\allowbreak{}frame} starts from a picture that already shows the shot. The picture fixes where the video starts: the framing, the camera position, each pose and the state of things. The prompt changes what happens after that, not the start. Describe only what changes from it: how the camera moves, what enters the frame, and each action, line of speech and end state the shot spec's \texttt{video\_\allowbreak{}prompt} asks for, in order, with none left out. Do not describe again the starting shot size, the place or how things already in the frame look, even when the prompt you start from does.\par
\medskip\textbf{Tools}\par\smallskip
Each action names a tool, its \texttt{prompt} and its input images, by their names in \texttt{Images you can attach}. The tool gets exactly these images, in the order you list them, and the system writes the file paths. The system runs only the tool, the images and the prompt; \texttt{cause}, \texttt{change} and \texttt{with\_\allowbreak{}shared} are recorded for the agent that decides which actions run, so anything the action should change, such as an image to attach, must be in the tool's fields.\par
\smallskip
\begin{itemize}
\item \texttt{generate\_\allowbreak{}image}: Draws a new image from the prompt and \texttt{references} (at least one). Nothing of this node's image is kept except what you attach. The system then makes the video from the new image with the \texttt{video\_\allowbreak{}prompt} in use. In the prompt, the k-th reference is ``Image k''. Costs \$0.07.
\item \texttt{edit\_\allowbreak{}image}: Edits this node's image, with any \texttt{references} attached. It keeps what the instruction does not change. The system then makes the video from the edited image with the \texttt{video\_\allowbreak{}prompt} in use. In the prompt, this node's image is ``Image 1'' and the k-th reference is ``Image k+1''. Costs \$0.07.
\item \texttt{generate\_\allowbreak{}video}: Makes a new video from the prompt and its \texttt{first\_\allowbreak{}frame}, which it always needs: this node's image or an image made earlier on this path. When the picture the video starts on is wrong for the shot, change the picture with \texttt{edit\_\allowbreak{}image} or \texttt{generate\_\allowbreak{}image}. The video is \texttt{duration} seconds long (a whole number from 3 to 10; the shot's duration when left out). The shot spec's \texttt{duration} is the planned length, not a limit, and a video made with another \texttt{duration} is judged against that length. Nothing of this node's video is kept. \texttt{first\_\allowbreak{}frame} is the image it starts on, and \texttt{last\_\allowbreak{}frame} the image it is asked to end on. Instead of a \texttt{last\_\allowbreak{}frame}, an action can give \texttt{end\_\allowbreak{}frame\_\allowbreak{}edit}: an instruction that edits the \texttt{first\_\allowbreak{}frame} into the picture the video ends on; the system makes that image and uses it as the last frame. With \texttt{references} attached next to the \texttt{first\_\allowbreak{}frame}, it often starts on a different picture instead of that frame; with the \texttt{first\_\allowbreak{}frame} alone it rarely does. In the prompt, the k-th reference is \texttt{\char60{}IMAGE\_\allowbreak{}REF\_\allowbreak{}k-1\char62{}}. Costs \$0.07 per second.
\item \texttt{edit\_\allowbreak{}video}: Changes colors and clothing in this node's video, or adds or removes an object, with any \texttt{references} attached. It keeps the rest of the video. It cannot change a person's face, actions, gestures, physics or the camera; for those, make a new video. In the prompt, the k-th reference is \texttt{\char60{}IMAGE\_\allowbreak{}REF\_\allowbreak{}k-1\char62{}}. Costs \$0.07 per second of the video.
\item \texttt{propagate\_\allowbreak{}frame\_\allowbreak{}edit}: Takes the frame of this node's video at \texttt{time\_\allowbreak{}s}, a time in seconds within the video, edits it with the prompt and any \texttt{references}, and carries a change of colors, clothing or objects through the whole video, keeping the rest; a changed face is not carried. In the prompt, the frame is ``Image 1'' and the k-th reference is ``Image k+1''. Costs \$0.07 + \$0.28 per second of the video, at least \$0.56.
\end{itemize}
\medskip\textbf{Output}\par\smallskip
Return one JSON object with \texttt{problems}, \texttt{focus}, \texttt{shared} and \texttt{actions} and nothing else.\par
\smallskip
\begin{itemize}
\item \texttt{problems}, \texttt{focus}, \texttt{shared}, and each action's \texttt{cause}, \texttt{change} and \texttt{with\_\allowbreak{}shared}: as in How to reason.
\item Each action also has \texttt{action} (one of the allowed tools), the images it takes (\texttt{references}, and \texttt{first\_\allowbreak{}frame} / \texttt{last\_\allowbreak{}frame} or \texttt{end\_\allowbreak{}frame\_\allowbreak{}edit} for \texttt{generate\_\allowbreak{}video}; see Tools), \texttt{time\_\allowbreak{}s} (only for \texttt{propagate\_\allowbreak{}frame\_\allowbreak{}edit}), \texttt{duration} (only for \texttt{generate\_\allowbreak{}video}) and \texttt{prompt} (see Writing the prompt).
\end{itemize}
\tcblower
\textbf{User:} Shot spec: \texttt{\{shot\}}\par
\smallskip
Images you can attach: \texttt{\{images\}}\par
\smallskip
Current node: \texttt{\{node\}}\par
\smallskip
Give at most \texttt{\{k\}} actions to run from this node, each one of: \texttt{\{tools\}}, most important first.\par
\end{promptbox}

\begin{promptbox}{Selector}
\textbf{System Prompt:} You choose the next step of a search that generates one shot of a multi-shot video. The search keeps a tree of videos of the shot. The first videos were generated from the shot's plan; every other video was made from an earlier one by one action that another agent proposed to fix what a judge found wrong with it. Each step runs a few proposed actions at once and adds the videos they make to the tree. Every action costs a generation, and the shot ends up with the video the judge rates best.\par
\smallskip
You are called before anything runs. You see only written evaluations, not the videos, and you do not see what a proposal will make. A node of the tree is a video. You decide which of the new nodes the search continues from, and for every proposal whether it runs now, waits or is dropped.\par
\medskip\textbf{Input}\par\smallskip
\begin{itemize}
\item \texttt{Shot}: what the shot must show (its plan's video prompt) and its \texttt{duration} in seconds.
\item \texttt{Tree}: every node, in the order they were made. Each has its \texttt{id}, its \texttt{parent} (absent for the first videos), and its \texttt{failures}: every item the judge marked \texttt{major} or \texttt{minor}, one line each, as \texttt{item (level): text}. A video also has \texttt{keyframe\_\allowbreak{}failures} when the picture it starts on has any: the failures the judge found in its first frame, judged as a still image against the plan's keyframe prompt and the reference images, in the same form. A video made with its parent's keyframe starts on the same picture and keeps these failures. A video made by an action also has \texttt{made\_\allowbreak{}by}: the \texttt{action} (tool), the items it was \texttt{aimed\_\allowbreak{}at}, the \texttt{cause} and the \texttt{change} its proposer wrote, what ran (the \texttt{images} attached, the \texttt{prompt} or instruction, a \texttt{duration} or \texttt{end\_\allowbreak{}frame\_\allowbreak{}edit} when it set one), and two facts the system computed against its parent: \texttt{now\_\allowbreak{}pass} (items the parent failed and this video passes) and \texttt{new} (items the parent passed and this video fails).
\item \texttt{Open}: the record of the major failures, computed by the system. One entry per item that is major in some video: the videos it is major \texttt{in}, and what the tree \texttt{tried} for it: each action that was aimed at it, with the video it was run \texttt{on}, its \texttt{change}, the video it \texttt{made}, and whether the whole item passes there (\texttt{fixed}).
\item \texttt{Proposals}: every proposed action that has not run, each for one video of the tree. Each has its \texttt{id}, its \texttt{node}, the items it is \texttt{aimed\_\allowbreak{}at}, the \texttt{cause} it assumes, the \texttt{change} it says it makes, and what it would run: the \texttt{action}, the \texttt{images} it attaches and the \texttt{prompt} or instruction.
\item \texttt{New}: the ids of the nodes made in the last step; empty before the first step.
\item \texttt{Run next}: how many proposals may run at most.
\item \texttt{Videos left}: how many more videos the search may make.
\end{itemize}
\medskip\textbf{How to choose}\par\smallskip
The judge decides what is wrong with a video and how much it matters; do not judge that again. What the judge's total does not say is which failure a video has and what was already tried for it, and that is what you choose from.\par
\smallskip
First go through the failures (\texttt{failures}). List each distinct major failure that is still in the tree, in a few words, telling the same failure by what its text says is wrong and not by its item. For each write the nodes made by an action aimed at it that changed what the video tool is told (\texttt{tried\_\allowbreak{}tool\_\allowbreak{}input}: the prompt, the duration or the end frame) and those made by one that changed what the video starts from (\texttt{tried\_\allowbreak{}start}: the keyframe, or no keyframe), whether any of them removed it, and \texttt{beyond\_\allowbreak{}repair}. A failure is beyond repair here when every video of the tree reports it, each list has nodes made by two different kinds of change (on the tool's input: a prompt rewrite, a duration, an end frame; on the start: a keyframe edit, a new keyframe, no keyframe), and none of those nodes removed it. What is left is then the tool itself. Until then a kind of change not yet tried for it counts as new, and a kind already tried is only another draw. A proposal aimed only at such failures is dropped, and a node whose only major failures are of this kind does not continue.\par
\smallskip
Then decide, for each node in \texttt{New}, whether the search continues from it. Write its \texttt{target}: the failure its action was aimed at, as the parent's evaluation words it. Then \texttt{target\_\allowbreak{}removed}: whether that failure is no longer reported in the new video. An item can hold several failures, so an item that still fails does not mean the target is still there; read the texts. The node continues when the target is removed, even when it has new failures: a new failure usually comes from the video being generated again, not from the change. It does not continue when the target is still reported; its parent's other proposals stay and are then the place to continue. The first nodes always stay, and nothing more runs from a node that does not continue.\par
\smallskip
Then, for each proposal, write in \texttt{same\_\allowbreak{}change\_\allowbreak{}as} the node made by an action that already ran with the same change for the same failure, on this node or another, or \texttt{none}. Compare what ran with what the proposal would run (the tool, the images, the part of the prompt rewritten and what it now asks for), not the wording or the cause their proposer names.\par
\smallskip
Then give each proposal its \texttt{decision}. \texttt{run}: it runs in this step, with its \texttt{rank} among the proposals that run (1 is the one you would run if only one could); at most \texttt{Run next} proposals, among those of the first nodes and of the nodes that continue, and no two that make the same change. \texttt{wait}: it does not run now and stays for later steps. \texttt{drop}: it is never run; only a proposal aimed only at a failure beyond repair, or one of a node that does not continue. A proposal that repeats a change whose video still has the failure waits behind every proposal that makes a new change: the same change again is only another draw, but a draw can still succeed.\par
\smallskip
Among the proposals left, prefer the one whose video would be left with few failures besides the ones it is aimed at. What a change keeps decides this. A change that keeps the video's keyframe keeps the keyframe's failures and everything in the video that comes from that picture. A change that draws a new keyframe or uses none keeps nothing of its video, so that video's other failures do not count against it.\par
\smallskip
A proposal also counts for more when its change acts on what could cause the failure and its tool can make that change. When every first video has the same failure, only a change to something they share can remove it.\par
\smallskip
Two kinds of proposal are worth a run: one that repeats a change that removed the same failure in another node, which uses what the record has shown to work, and one that makes a change no action has yet made for its failure, which tests a cause not yet tested. When both kinds are there, run proposals of both instead of filling the step with one kind.\par
\smallskip
Among proposals that are otherwise equal, prefer one that changes an input that no proposal already chosen for this step changes, so that one step does not test the same input several times. Before anything has run there is no record to decide from, and this is what decides: run proposals that change different inputs, and take them from different first videos, since each started from its own keyframe.\par
\medskip\textbf{Output}\par\smallskip
Return valid JSON only:\par
\smallskip
\begin{lstlisting}
{
  "failures": [{"failure": "...", "tried_tool_input": ["v4"], "tried_start": ["v6"], "removed_in": [], "beyond_repair": true}],
  "nodes": [{"id": "v4", "target": "...", "target_removed": true, "why": "...", "continue": true}],
  "proposals": [{"id": "v3:2", "same_change_as": "v4", "why": "...", "decision": "run", "rank": 1}],
  "reason": "..."
}
\end{lstlisting}
\smallskip
\texttt{failures} has one entry per distinct major failure. \texttt{nodes} has one entry per node in \texttt{New}. \texttt{proposals} has one entry per proposal, in the given order. Each \texttt{why} is one sentence, written before the decision it explains. \texttt{rank} is 0 for a proposal that does not run. \texttt{reason} is one or two sentences on the step as a whole.\par
\tcblower
\textbf{User:} Shot: \texttt{\{shot\}}\par
\smallskip
Tree: \texttt{\{tree\}}\par
\smallskip
Open: \texttt{\{open\}}\par
\smallskip
Proposals: \texttt{\{proposals\}}\par
\smallskip
New: \texttt{\{new\}}\par
\smallskip
Run next: \texttt{\{b\}}\par
\smallskip
Videos left: \texttt{\{left\}}\par
\end{promptbox}

\begin{promptbox}{Connector}
\textbf{System Prompt:} You connect the shots of a multi-shot video, so that a character, object or place in several shots looks the same in each and changes only when the script changes it. The models do not see other shots, and they draw anything without a reference image anew each time, so its look differs between shots even when the prompts describe it the same way. A shot has just been generated. You give the characters, objects and places it shows to the shots after it as reference images, and update the next shot. The next shot is then generated from what you return: an image model draws its first frame from \texttt{keyframe\_\allowbreak{}prompt} and its reference images, and a video model turns that frame into a clip from \texttt{video\_\allowbreak{}prompt}.\par
\medskip\textbf{Input}\par\smallskip
\begin{itemize}
\item The attached video: the final video of the shot that just ended.
\item The attached reference images, each labelled with its name.
\item \texttt{Script}: the whole script of the video.
\item \texttt{Shots}: this shot and the shots after it, in order, each with \texttt{shot\_\allowbreak{}id}, \texttt{transition}, \texttt{script\_\allowbreak{}text}, \texttt{references}, \texttt{keyframe\_\allowbreak{}prompt} and \texttt{video\_\allowbreak{}prompt}.
\item \texttt{Current shot}: the \texttt{shot\_\allowbreak{}id} of the shot that just ended.
\end{itemize}
\medskip\textbf{What changed}\par\smallskip
Go through each character and object that a later shot's \texttt{script\_\allowbreak{}text} names and that has no reference image, however small, and check whether the video shows it. List in \texttt{changes}:\par
\smallskip
\begin{itemize}
\item \texttt{new\_\allowbreak{}object}: each of them the video shows, whether or not the prompts already describe it. A place is not an object.
\item \texttt{state\_\allowbreak{}change}: each lasting change in how a character or object with a reference image looks, such as a hat taken off or a torn sleeve. Pose, position, framing and expression are not lasting changes.
\item \texttt{place}: the place this video shows, when a later shot's \texttt{script\_\allowbreak{}text} is set in the same place (the same room, street, table or building), at the same or another time of day, and no reference image shows it yet.
\end{itemize}
\smallskip
For each, \texttt{seen} says what the video shows and \texttt{time\_\allowbreak{}s} when it shows it best. \texttt{carries\_\allowbreak{}over} says whether a later shot should use it as the video shows it. The script decides: it is false when every later shot's \texttt{script\_\allowbreak{}text} that shows it has it look different from the video, and for a change the script does not ask for and no later shot needs, which comes from the generator. Being elsewhere, held or hidden is not looking different. It is also false for an object the video never shows whole, uncovered and large enough for its details to be seen: a reference made from such a view would be guessed, and a later shot that shows the object better can give its reference then. A place carries over when a later shot is set in it; its time of day, light and weather may differ.\par
\medskip\textbf{Reference updates}\par\smallskip
For each change with \texttt{carries\_\allowbreak{}over} true, give one entry in \texttt{reference\_\allowbreak{}updates}:\par
\smallskip
\begin{itemize}
\item \texttt{crop}, for a \texttt{new\_\allowbreak{}object}: \texttt{name}, a short name for it; \texttt{description}, what it is; \texttt{time\_\allowbreak{}s}, a moment where it is clearly visible, as whole and as large as it gets; and \texttt{box}, its box in that frame as [y\_\allowbreak{}min, x\_\allowbreak{}min, y\_\allowbreak{}max, x\_\allowbreak{}max] from 0 to 1000.
\item \texttt{edit}, for a \texttt{state\_\allowbreak{}change}: \texttt{name}, the reference to change, and \texttt{instruction}, the change and that everything else stays the same. Never change a face.
\item \texttt{place}, for a \texttt{place}: \texttt{name}, a short name for it; \texttt{description}, what it is and its fixed parts (layout, furniture, windows, walls, fixed objects); and \texttt{time\_\allowbreak{}s}, a moment where the most of the place is visible and the least of it is covered by people. The system removes the people, and the small things they carry or handle, from that frame; those keep their own references.
\end{itemize}
\medskip\textbf{The next shot}\par\smallskip
Give the changes to the next shot's prompts in \texttt{keyframe\_\allowbreak{}edits} and \texttt{video\_\allowbreak{}edits}, and its references in \texttt{references}. Each edit has \texttt{old}, a passage copied exactly from that prompt that occurs in it once, and \texttt{new}, its replacement. The rest of the prompt stays as it is, so make \texttt{old} as short as it can be. Give no edit when the next shot's prompts need no change.\par
\smallskip
\texttt{references} keeps the shot's references in their order, then adds each other reference image, given or just made in \texttt{reference\_\allowbreak{}updates}, whose character, object or place the next shot's \texttt{keyframe\_\allowbreak{}prompt} mentions or is set in. Compare each image with how the shot's prompts describe it, and leave it out when they differ. In \texttt{keyframe\_\allowbreak{}prompt}, name each added reference as ``Image k'' by its place in the list, where the prompt mentions it; for a place, where the prompt names the setting, and keep the time of day, light and weather the shot's prompt gives, since the place image only shows its layout and fixed parts. Only the image model gets the references, so \texttt{video\_\allowbreak{}prompt} never names an image: \texttt{video\_\allowbreak{}edits} only changes what it says about a character or object whose state changed.\par
\smallskip
Keep what the shot's \texttt{script\_\allowbreak{}text} asks for: its action, place, framing and props. The models do not see other shots, so never write ``again'' or ``the same''. Write in English.\par
\medskip\textbf{Output}\par\smallskip
Return one JSON object with \texttt{changes}, \texttt{reference\_\allowbreak{}updates}, \texttt{keyframe\_\allowbreak{}edits}, \texttt{video\_\allowbreak{}edits}, \texttt{references} and \texttt{reason}, and nothing else.\par
\smallskip
\begin{itemize}
\item \texttt{reason}: what you changed in the next shot and why, or that nothing needed to change, and why each change with \texttt{carries\_\allowbreak{}over} false does not carry over.
\end{itemize}
\tcblower
\textbf{User:} The final video of the shot that just ended: \textit{$<$video$>$}\par
\smallskip
Reference image: \texttt{\{label\}} \textit{$<$image$>$} ...\par
\smallskip
Script: \texttt{\{script\}}\par
\smallskip
Shots: \texttt{\{shots\}}\par
\smallskip
Current shot: \texttt{\{shot\_\allowbreak{}id\}}\par
\end{promptbox}

\begin{promptbox}{Connector: Objects in Words}
\textbf{System Prompt:} You describe objects for the next shot of a multi-shot video. A shot has just been generated, and some objects it shows are needed in the next shot but have no reference image, because the video shows them too small or covered. The next shot is generated from its prompts alone for these objects, so the models draw them anew and they look different. You add to the next shot's prompts what the video shows of each object, so that it looks the same there.\par
\medskip\textbf{Input}\par\smallskip
\begin{itemize}
\item The attached video: the final video of the shot that just ended.
\item \texttt{Objects}: each object with its \texttt{name}, what the video shows of it (\texttt{seen}) and when it shows it best (\texttt{time\_\allowbreak{}s}).
\item \texttt{Next shot}: its \texttt{script\_\allowbreak{}text}, \texttt{keyframe\_\allowbreak{}prompt} and \texttt{video\_\allowbreak{}prompt}.
\end{itemize}
\medskip\textbf{What to do}\par\smallskip
For each object the next shot's prompts mention, look at it in the video and write in \texttt{description} what a viewer notices of it at a glance: what kind of thing it is, its colour, material and shape. Leave out what cannot be seen in the video, and anything the next shot's \texttt{script\_\allowbreak{}text} says otherwise.\par
\smallskip
Then add the description where each prompt names the object: in \texttt{keyframe\_\allowbreak{}edits} for \texttt{keyframe\_\allowbreak{}prompt} and in \texttt{video\_\allowbreak{}edits} for \texttt{video\_\allowbreak{}prompt}. Each edit has \texttt{old}, a passage copied exactly from that prompt that occurs in it once, and \texttt{new}, its replacement. Make \texttt{old} as short as it can be, and keep everything else the prompt says. Give no edit for an object the prompts do not mention or already describe as the video shows it. Give none either where the next shot's \texttt{script\_\allowbreak{}text} has another thing in its place, such as another tool or another garment.\par
\smallskip
The models do not see other shots, so never write ``again'' or ``the same''. Write in English.\par
\medskip\textbf{Output}\par\smallskip
Return one JSON object with \texttt{objects} (each with \texttt{name} and \texttt{description}), \texttt{keyframe\_\allowbreak{}edits} and \texttt{video\_\allowbreak{}edits}, and nothing else.\par
\tcblower
\textbf{User:} The final video of the shot that just ended: \textit{$<$video$>$}\par
\smallskip
Objects: \texttt{\{objects\}}\par
\smallskip
Next shot: \texttt{\{next\_\allowbreak{}shot\}}\par
\end{promptbox}

\clearpage
{
    \small
    \bibliographystyle{ieeenat_fullname}
    \bibliography{main}

@String(CVPR= {IEEE Conf. Comput. Vis. Pattern Recog.})

@String(ICCV= {Int. Conf. Comput. Vis.})

@String(CVPR  = {CVPR})

@String(ICCV  = {ICCV})

@inproceedings{yang2025cogvideox,
  title={Cogvideox: Text-to-video diffusion models with an expert transformer},
  author={Yang, Zhuoyi and Teng, Jiayan and Zheng, Wendi and Ding, Ming and Huang, Shiyu and Xu, Jiazheng and Yang, Yuanming and Hong, Wenyi and Zhang, Xiaohan and Feng, Guanyu and others},
  booktitle={International Conference on Learning Representations},
  volume={2025},
  pages={83048--83077},
  year={2025}
}

@article{wan2025wan,
  title={Wan: Open and advanced large-scale video generative models},
  author={Wan, Team and Wang, Ang and Ai, Baole and Wen, Bin and Mao, Chaojie and Xie, Chen-Wei and Chen, Di and Yu, Feiwu and Zhao, Haiming and Yang, Jianxiao and others},
  journal={arXiv preprint arXiv:2503.20314},
  year={2025}
}

@article{wu2025hunyuanvideo,
  title={Hunyuanvideo 1.5 technical report},
  author={Wu, Bing and Zou, Chang and Li, Changlin and Huang, Duojun and Yang, Fang and Tan, Hao and Peng, Jack and Wu, Jianbing and Xiong, Jiangfeng and Jiang, Jie and others},
  journal={arXiv preprint arXiv:2511.18870},
  year={2025}
}

@article{seedance2026seedance,
  title={Seedance 2.0: Advancing video generation for world complexity},
  author={Seedance, Team and Chen, De and Chen, Liyang and Chen, Xin and Chen, Ying and Chen, Zhuo and Chen, Zhuowei and Cheng, Feng and Cheng, Tianheng and Cheng, Yufeng and others},
  journal={arXiv preprint arXiv:2604.14148},
  year={2026}
}

@article{team2025kling,
  title={Kling-omni technical report},
  author={Team, Kling and Chen, Jialu and Ci, Yuanzheng and Du, Xiangyu and Feng, Zipeng and Gai, Kun and Guo, Sainan and Han, Feng and He, Jingbin and He, Kang and others},
  journal={arXiv preprint arXiv:2512.16776},
  year={2025}
}

@misc{google2026gemini38flash,
  author       = {{Google}},
  title        = {Gemini 3.8 Flash},
  year         = {2026},
  howpublished = {\url{https://aistudio.google.com/docs/models/gemini-3.8-flash}}
}

@misc{google2026nanobanana2,
  author       = {{Google}},
  title        = {Gemini 3.1 Flash Image (Nano Banana 2)},
  year         = {2026},
  howpublished = {\url{https://aistudio.google.com/docs/models/gemini-3.1-flash-image}}
}

@misc{google2026omni12flash,
  author       = {{Google DeepMind}},
  title        = {Gemini Omni 1.2 Flash},
  year         = {2026},
  howpublished = {\url{https://deepmind.google/models/model-cards/gemini-omni-1-2-flash/}}
}

@article{lin2023videodirectorgpt,
  title={Videodirectorgpt: Consistent multi-scene video generation via llm-guided planning},
  author={Lin, Han and Zala, Abhay and Cho, Jaemin and Bansal, Mohit},
  journal={arXiv preprint arXiv:2309.15091},
  year={2023}
}

@article{zhou2024storydiffusion,
  title={Storydiffusion: Consistent self-attention for long-range image and video generation},
  author={Zhou, Yupeng and Zhou, Daquan and Cheng, Ming-Ming and Feng, Jiashi and Hou, Qibin},
  journal={Advances in Neural Information Processing Systems},
  volume={37},
  pages={110315--110340},
  year={2024}
}

@inproceedings{zhao2025moviedreamer,
  title={Moviedreamer: Hierarchical generation for coherent long visual sequences},
  author={Zhao, Canyu and Liu, Mingyu and Wang, Wen and Chen, Weihua and Wang, Fan and Chen, Hao and Zhang, Bo and Shen, Chunhua},
  booktitle={International Conference on Learning Representations},
  volume={2025},
  pages={50060--50090},
  year={2025}
}

@inproceedings{meng2026holocine,
  title={Holocine: Holistic generation of cinematic multi-shot long video narratives},
  author={Meng, Yihao and Ouyang, Hao and Yu, Yue and Wang, Qiuyu and Wang, Wen and Cheng, Ka Leong and Wang, Hanlin and Ma, Shuailei and Li, Yixuan and Chen, Cheng and others},
  booktitle={Proceedings of the IEEE/CVF conference on computer vision and pattern recognition},
  pages={461--471},
  year={2026}
}

@inproceedings{an2026onestory,
  title={Onestory: Coherent multi-shot video generation with adaptive memory},
  author={An, Zhaochong and Jia, Menglin and Qiu, Haonan and Zhou, Zijian and Huang, Xiaoke and Liu, Zhiheng and Ren, Weiming and Kahatapitiya, Kumara and Liu, Ding and He, Sen and others},
  booktitle={Proceedings of the IEEE/CVF conference on computer vision and pattern recognition},
  pages={16173--16184},
  year={2026}
}

@inproceedings{li2024anim,
  title={Anim-director: A large multimodal model powered agent for controllable animation video generation},
  author={Li, Yunxin and Shi, Haoyuan and Hu, Baotian and Wang, Longyue and Zhu, Jiashun and Xu, Jinyi and Zhao, Zhen and Zhang, Min},
  booktitle={SIGGRAPH Asia 2024 Conference Papers},
  pages={1--11},
  year={2024}
}

@article{hu2024storyagent,
  title={Storyagent: Customized storytelling video generation via multi-agent collaboration},
  author={Hu, Panwen and Jiang, Jin and Chen, Jianqi and Han, Mingfei and Liao, Shengcai and Chang, Xiaojun and Liang, Xiaodan},
  journal={arXiv preprint arXiv:2411.04925},
  year={2024}
}

@article{zheng2024videogen,
  title={Videogen-of-thought: Step-by-step generating multi-shot video with minimal manual intervention},
  author={Zheng, Mingzhe and Xu, Yongqi and Huang, Haojian and Ma, Xuran and Liu, Yexin and Shu, Wenjie and Pang, Yatian and Tang, Feilong and Chen, Qifeng and Yang, Harry and others},
  journal={arXiv preprint arXiv:2412.02259},
  year={2024}
}

@article{wu2025automated,
  title={Automated movie generation via multi-agent cot planning},
  author={Wu, Weijia and Zhu, Zeyu and Shou, Mike Zheng},
  journal={arXiv preprint arXiv:2503.07314},
  year={2025}
}

@inproceedings{shi2025animaker,
  title={Animaker: Multi-agent animated storytelling with mcts-driven clip generation},
  author={Shi, Haoyuan and Li, Yunxin and Chen, Xinyu and Wang, Longyue and Hu, Baotian and Zhang, Min},
  booktitle={Proceedings of the SIGGRAPH Asia 2025 Conference Papers},
  pages={1--11},
  year={2025}
}

@inproceedings{wang2026mavis,
  title={MAViS: A multi-agent framework for long-sequence video storytelling},
  author={Wang, Qian and Huang, Ziqi and Jia, Ruoxi and Debevec, Paul and Yu, Ning},
  booktitle={Proceedings of the 19th Conference of the European Chapter of the Association for Computational Linguistics (Volume 1: Long Papers)},
  pages={2273--2295},
  year={2026}
}

@article{liang2025univa,
  title={Univa: Universal video agent towards open-source next-generation video generalist},
  author={Liang, Zhengyang and Zhang, Daoan and Zhou, Huichi and Huang, Rui and Li, Bobo and Zhang, Yuechen and Wu, Shengqiong and Wang, Xiaohan and Luo, Jiebo and Liao, Lizi and others},
  journal={arXiv preprint arXiv:2511.08521},
  year={2025}
}

@article{zeng2025coagent,
  title={CoAgent: Collaborative Planning and Consistency Agent for Coherent Video Generation},
  author={Zeng, Qinglin and Cai, Kaitong and Chen, Ruiqi and Lv, Qinhan and Wang, Keze},
  journal={arXiv preprint arXiv:2512.22536},
  year={2025}
}

@article{huang2026vimax,
  title={ViMax: Agentic Video Generation},
  author={Huang, Lingxuan and He, Sizhe and Zhou, Hengji and Nie, Liqiang and Xia, Lianghao and Huang, Chao},
  journal={arXiv preprint arXiv:2606.07649},
  year={2026}
}

@article{song2026co,
  title={Co-Director: Agentic Generative Video Storytelling},
  author={Song, Yale and Song, Yiwen and Losier, Nick and Hodson, Nathan and Jin, Ye and Zhu, Rhyard and Xu, Yan and Vlasic, Daniel and Claassen, Carina and Leon, Jasmine and others},
  journal={arXiv preprint arXiv:2604.24842},
  year={2026}
}

@article{yin2026closed,
  title={Closed-Loop Triplet Synergistic Generation for Long-Form Video},
  author={Yin, Xinlei and Peng, Xiulian and Li, Xiao and Xiong, Zhiwei and Lu, Yan},
  journal={arXiv preprint arXiv:2606.16184},
  year={2026}
}

@article{song2026vqqa,
  title={Vqqa: An agentic approach for video evaluation and quality improvement},
  author={Song, Yiwen and Pfister, Tomas and Song, Yale},
  journal={arXiv preprint arXiv:2603.12310},
  year={2026}
}

@article{sun2026muse,
  title={MUSE: A Multi-agent Framework for Unconstrained Story Envisioning via Closed-Loop Cognitive Orchestration},
  author={Sun, Wenzhang and Wang, Zhenyu and Hu, Zhangchi and Wang, Chunfeng and Li, Hao and Chen, Wei},
  journal={arXiv preprint arXiv:2602.03028},
  year={2026}
}

@inproceedings{chen2026better,
  title={Better Call CineCrew: Consistent Ultra-Long Narrative-to-Film Generation},
  author={Chen, Jiaben and Dong, Sixun and Zhou, Qinhong and Ma, Raine and Dou, Zhiyang and Matusik, Wojciech and Gan, Chuang},
  booktitle={European Conference on Computer Vision},
  pages={338--355},
  year={2026},
  organization={Springer}
}

@inproceedings{liu2025video,
  title={Video-t1: Test-time scaling for video generation},
  author={Liu, Fangfu and Wang, Hanyang and Cai, Yimo and Zhang, Kaiyan and Zhan, Xiaohang and Duan, Yueqi},
  booktitle={2025 IEEE/CVF International Conference on Computer Vision (ICCV)},
  pages={18671--18681},
  year={2025},
  organization={IEEE}
}

@article{jun2026temporal,
  title={Temporal Backtracking Search for Test-time Generative Video Reasoning},
  author={Jun, Sejoon and Ding, Zheng and Su, Huangyuan and Ye, Weirui and Du, Yilun},
  journal={arXiv preprint arXiv:2606.13861},
  year={2026}
}

@article{subramaniam2026previewdiff,
  title={PreviewDiff: Multimodal Critic-Guided Search over Diffusion Latents},
  author={Subramaniam, Vighnesh and Katz, Boris and Cheung, Brian and Li, Chun-Liang and Pfister, Tomas and Song, Yale},
  journal={arXiv preprint arXiv:2609.36199},
  year={2026}
}

@article{he2025scaling,
  title={Scaling image and video generation via test-time evolutionary search},
  author={He, Haoran and Liang, Jiajun and Wang, Xintao and Wan, Pengfei and Zhang, Di and Gai, Kun and Pan, Ling},
  journal={arXiv preprint arXiv:2505.17618},
  year={2025}
}

@article{he2026test,
  title={Test-Time Scaling for Video Diffusion Models via Diagnosis-Guided Candidate Recycling},
  author={He, Hangzhou and Duan, Lunhao and Zhao, Shanshan and Li, Kaiwen and Chen, Qing-Guo and Luo, Weihua and Lu, Yanye},
  journal={arXiv preprint arXiv:2608.29322},
  year={2026}
}

@inproceedings{long2026vista,
  title={Vista: A test-time self-improving video generation agent},
  author={Long, Do Xuan and Wan, Xingchen and Nakhost, Hootan and Lee, Chen-Yu and Pfister, Tomas and Arik, Sercan {\"O}},
  booktitle={Proceedings of the IEEE/CVF conference on computer vision and pattern recognition},
  pages={6021--6032},
  year={2026}
}

@article{lai2026groundshot,
  title={Groundshot: Visually consistent multi-shot long video generation via entity-grounded shot scheduling},
  author={Lai, Yixuan and Shao, Tianjia and Dou, Weijia and Zhu, Siyu and Wang, Jingdong},
  journal={arXiv preprint arXiv:2606.20799},
  year={2026}
}

@article{madaan2023self,
  title={Self-refine: Iterative refinement with self-feedback},
  author={Madaan, Aman and Tandon, Niket and Gupta, Prakhar and Hallinan, Skyler and Gao, Luyu and Wiegreffe, Sarah and Alon, Uri and Dziri, Nouha and Prabhumoye, Shrimai and Yang, Yiming and others},
  journal={Advances in neural information processing systems},
  volume={36},
  pages={46534--46594},
  year={2023}
}

@inproceedings{gou2024critic,
  title={Critic: Large language models can self-correct with tool-interactive critiquing},
  author={Gou, Zhibin and Shao, Zhihong and Gong, Yeyun and Yang, Yujiu and Duan, Nan and Chen, Weizhu and others},
  booktitle={International Conference on Learning Representations},
  volume={2024},
  pages={57734--57811},
  year={2024}
}

@article{yao2023tree,
  title={Tree of thoughts: Deliberate problem solving with large language models},
  author={Yao, Shunyu and Yu, Dian and Zhao, Jeffrey and Shafran, Izhak and Griffiths, Tom and Cao, Yuan and Narasimhan, Karthik},
  journal={Advances in neural information processing systems},
  volume={36},
  pages={11809--11822},
  year={2023}
}

@article{wang2022self,
  title={Self-consistency improves chain of thought reasoning in language models},
  author={Wang, Xuezhi and Wei, Jason and Schuurmans, Dale and Le, Quoc and Chi, Ed and Narang, Sharan and Chowdhery, Aakanksha and Zhou, Denny},
  journal={arXiv preprint arXiv:2203.11171},
  year={2022}
}

@inproceedings{hao2023reasoning,
  title={Reasoning with language model is planning with world model},
  author={Hao, Shibo and Gu, Yi and Ma, Haodi and Hong, Joshua and Wang, Zhen and Wang, Daisy and Hu, Zhiting},
  booktitle={Proceedings of the 2023 conference on empirical methods in natural language processing},
  pages={8154--8173},
  year={2023}
}

@article{zhou2023language,
  title={Language agent tree search unifies reasoning acting and planning in language models},
  author={Zhou, Andy and Yan, Kai and Shlapentokh-Rothman, Michal and Wang, Haohan and Wang, Yu-Xiong},
  journal={arXiv preprint arXiv:2310.04406},
  year={2023}
}

@article{yang2026tooltree,
  title={Tooltree: Efficient llm agent tool planning via dual-feedback monte carlo tree search and bidirectional pruning},
  author={Yang, Shuo and Han, Soyeon Caren and Ding, Yihao and Wang, Shuhe and Hoy, Eduard},
  journal={arXiv preprint arXiv:2603.12740},
  year={2026}
}

@inproceedings{shi2026msvbench,
  title={Msvbench: Towards human-level evaluation of multi-shot video generation},
  author={Shi, Haoyuan and Li, Yunxin and Deng, Nanhao and Xu, Zhenran and Chen, Xinyu and Wang, Longyue and Hu, Baotian and Zhang, Min},
  booktitle={Findings of the Association for Computational Linguistics: ACL 2026},
  pages={24034--24058},
  year={2026}
}

@article{wei2026msavbench,
  title={MSAVBench: Towards Comprehensive and Reliable Evaluation of Multi-Shot Audio-Video Generation},
  author={Wei, Yujie and Han, Yujin and Chen, Zhekai and Li, Yongming and Jiang, Kaixun and Liu, Zhihang and Li, Quanhao and Qing, Zhiwu and Wang, Xiang and Xing, Zhen and others},
  journal={arXiv preprint arXiv:2605.20183},
  year={2026}
}

@article{he2026entitybench,
  title={EntityBench: Towards Entity-Consistent Long-Range Multi-Shot Video Generation},
  author={He, Ruozhen and Wei, Meng and Yang, Ziyan and Ordonez, Vicente},
  journal={arXiv preprint arXiv:2605.15199},
  year={2026}
}

@misc{runway2026aleph2,
  author       = {{Runway}},
  title        = {Aleph 2},
  howpublished = {\url{https://runwayml.com/product/aleph-2}},
  year         = {2026}
}

@inproceedings{huang2024vbench,
  title={{Vbench}: Comprehensive benchmark suite for video generative models},
  author={Huang, Ziqi and He, Yinan and Yu, Jiashuo and Zhang, Fan and Si, Chenyang and Jiang, Yuming and Zhang, Yuanhan and Wu, Tianxing and Jin, Qingyang and Chanpaisit, Nattapol and others},
  booktitle={2024 IEEE/CVF Conference on Computer Vision and Pattern Recognition (CVPR)},
  pages={21807--21818},
  year={2024},
  organization={IEEE}
}

@inproceedings{wu2023exploring,
  title={Exploring video quality assessment on user generated contents from aesthetic and technical perspectives},
  author={Wu, Haoning and Zhang, Erli and Liao, Liang and Chen, Chaofeng and Hou, Jingwen and Wang, Annan and Sun, Wenxiu and Yan, Qiong and Lin, Weisi},
  booktitle={2023 IEEE/CVF International Conference on Computer Vision (ICCV)},
  pages={20087--20097},
  year={2023},
  organization={IEEE}
}

@inproceedings{ke2021musiq,
  title={{Musiq}: Multi-scale image quality transformer},
  author={Ke, Junjie and Wang, Qifei and Wang, Yilin and Milanfar, Peyman and Yang, Feng},
  booktitle={2021 IEEE/CVF International Conference on Computer Vision (ICCV)},
  pages={5128--5137},
  year={2021},
  organization={IEEE}
}

@inproceedings{deng2019arcface,
  title={{Arcface}: Additive angular margin loss for deep face recognition},
  author={Deng, Jiankang and Guo, Jia and Xue, Niannan and Zafeiriou, Stefanos},
  booktitle={Proceedings of the IEEE/CVF conference on computer vision and pattern recognition},
  pages={4690--4699},
  year={2019}
}

@inproceedings{liu2024grounding,
  title={{Grounding dino}: Marrying dino with grounded pre-training for open-set object detection},
  author={Liu, Shilong and Zeng, Zhaoyang and Ren, Tianhe and Li, Feng and Zhang, Hao and Yang, Jie and Jiang, Qing and Li, Chunyuan and Yang, Jianwei and Su, Hang and others},
  booktitle={European conference on computer vision},
  pages={38--55},
  year={2024},
  organization={Springer}
}

@inproceedings{caron2021emerging,
  title={Emerging properties in self-supervised vision transformers},
  author={Caron, Mathilde and Touvron, Hugo and Misra, Ishan and J{\'e}gou, Herv{\'e} and Mairal, Julien and Bojanowski, Piotr and Joulin, Armand},
  booktitle={2021 IEEE/CVF international conference on computer vision (ICCV)},
  pages={9630--9640},
  year={2021},
  organization={IEEE}
}

@InProceedings{pmlr-v139-radford21a,
  title = 	 {Learning Transferable Visual Models From Natural Language Supervision},
  author =       {Radford, Alec and Kim, Jong Wook and Hallacy, Chris and Ramesh, Aditya and Goh, Gabriel and Agarwal, Sandhini and Sastry, Girish and Askell, Amanda and Mishkin, Pamela and Clark, Jack and Krueger, Gretchen and Sutskever, Ilya},
  booktitle = 	 {Proceedings of the 38th International Conference on Machine Learning},
  pages = 	 {8748--8763},
  year = 	 {2021},
  editor = 	 {Meila, Marina and Zhang, Tong},
  volume = 	 {139},
  series = 	 {Proceedings of Machine Learning Research},
  month = 	 {18--24 Jul},
  publisher =    {PMLR}
}

@misc{minimax2026h3,
  author       = {{MiniMax}},
  title        = {{MiniMax H3}: An Open Model Breaking the Boundaries between Tasks and Modalities},
  howpublished = {\url{https://www.minimax.io/blog/minimax-h3}},
  year         = {2026}
}

@misc{qwen38,
    title = {{Qwen3.8-Max}: A New Bar for Coding and Cowork},
    howpublished = {\url{https://qwen.ai/blog?id=qwen3.8}},
    author = {{Qwen Team}},
    month = {August},
    year = {2026}
}

@misc{qwen2026image21,
    title  = {{Qwen-Image-2.1}: Compact, Efficient, and Unified Image Creation},
    howpublished = {\url{https://qwen.ai/blog?id=qwen-image-2.1}},
    author = {{Qwen Team}},
    month  = {September},
    year   = {2026}
}

@inproceedings{kwon2023efficient,
  title={Efficient memory management for large language model serving with pagedattention},
  author={Kwon, Woosuk and Li, Zhuohan and Zhuang, Siyuan and Sheng, Ying and Zheng, Lianmin and Yu, Cody Hao and Gonzalez, Joseph and Zhang, Hao and Stoica, Ion},
  booktitle={Proceedings of the 29th symposium on operating systems principles},
  pages={611--626},
  year={2023}
}
}
\end{document}